\documentclass[10pt,twocolumn,letterpaper]{article}
\PassOptionsToPackage{table}{xcolor}

\usepackage[pagenumbers]{cvpr}
\usepackage[T1]{fontenc}
\usepackage{multirow}
\usepackage{makecell}
\usepackage{tabularx}
\usepackage{xurl}
\usepackage{microtype}
\usepackage{placeins}
\usepackage{stfloats}
\usepackage{algorithm}
\usepackage[noend]{algpseudocode}
\DeclareFontShape{OMX}{cmex}{m}{n}{<->cmex10}{}
\definecolor{baselinegray}{gray}{0.94}

\definecolor{cvprblue}{rgb}{0.21,0.49,0.74}
\usepackage[pagebackref,breaklinks,colorlinks,allcolors=cvprblue]{hyperref}

\newcommand{\attentionappendix}{Supplementary Material}

\title{IAPure: Rethinking Purification-Resistant Personalization Defenses via Identity-Aware Diffusion Purification}
\author{Yunfeng Diao\qquad Kang Yang\\
Hefei University of Technology}

\hypersetup{pdftitle={IAPure: Rethinking Purification-Resistant Personalization Defenses via Identity-Aware Diffusion Purification},pdfauthor={Yunfeng Diao and Kang Yang}}
\begin{document}
\raggedbottom
\maketitle
\begin{abstract}

Text-to-image personalization raises concerns about unauthorized reproduction of personal identities, motivating protective perturbations that disrupt identity learning. Recent purification-resistant defenses further strengthen this protection by making perturbations harder to separate from meaningful image content. However, resistance to existing purifiers does not necessarily imply that the protected identity is unrecoverable. We find that protective perturbations substantially suppress person-token cross-attention within facial regions, while existing image-level purifiers fail to consistently restore these responses despite preserving recognizable appearance. This reveals a significant gap between image-level purification and the recovery of person-related semantics. To address this gap, we propose IAPure, an identity-aware diffusion purification method that combines person-token attention guidance with stepwise reconstruction anchoring to recover suppressed semantic responses while preserving identity-specific appearance. A post-purification image refinement module further mitigates denoising-induced blurring and improves visual clarity. Experiments on CelebA-HQ and VGGFace2 demonstrate that IAPure achieves the best identity recovery across all ten dataset--defense settings, improving average ISM by 10.4\% over the strongest baseline while exhibiting strong robustness and generalization. Our findings expose remaining vulnerabilities in purification-resistant defenses and highlight the need to evaluate identity protection against semantic-aware purification. The code will be shared upon acceptance.

\end{abstract}
\vspace{-18pt}

\begin{figure}[!t]
    \centering
    \includegraphics[width=\columnwidth]{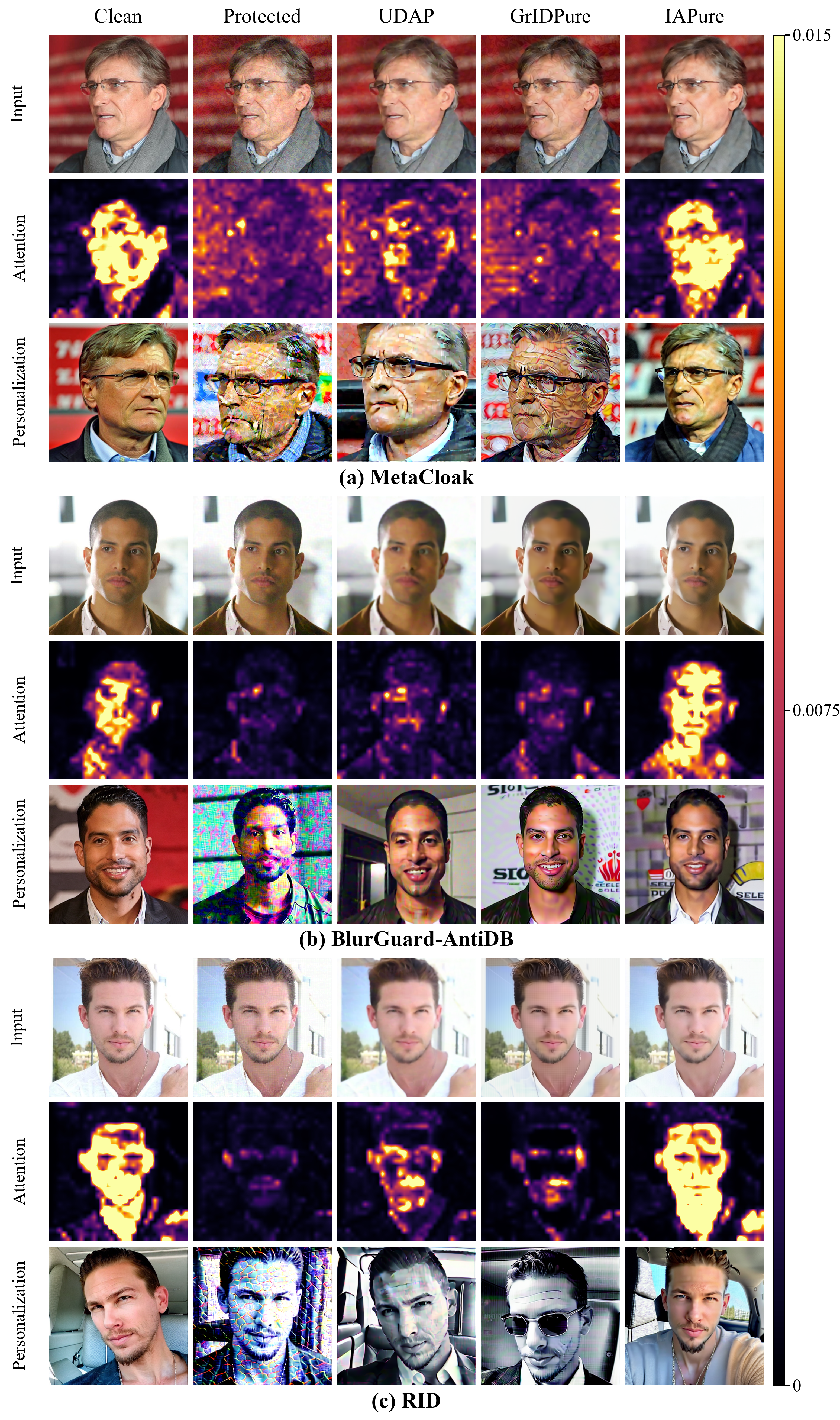}
    \vspace{-0.6cm}
    \caption{Qualitative comparison of inputs, attention maps, and personalization results. Attention maps show \textit{person}-token cross-attention from frozen SD v1.5 at $t=25$, using a shared color scale with brighter colors indicating stronger attention.}
    \label{fig:attention_visual}
    \vspace{-0.5cm}
\end{figure}

\section{Introduction}
\label{sec:introduction}
Text-to-image diffusion models such as Stable Diffusion~\citep{rombach2022highresolution} can learn a person's visual identity from only a few reference images through personalization techniques such as DreamBooth~\citep{ruiz2023dreambooth}, Textual Inversion~\citep{gal2022image}, and LoRA~\citep{hu2022lora}. While enabling flexible subject-driven generation, this capability raises concerns about unauthorized personalization of personal photographs~\citep{vanle2023antidreambooth,MSGM}. To mitigate this risk, existing defenses introduce protective perturbations that disrupt identity learning during personalization~\citep{vanle2023antidreambooth,wang2024simac,liu2024disdiff}. However, attackers can weaken this protection through input purification before personalization~\citep{nie2022diffusion,zhao2024can,zheng2026universal,Jiang2023Unlearnable}. In response, recent purification-resistant defenses~\citep{liu2024metacloak,onikubo2024hfadb,kim2025blurguard,yang2025antipure} seek to withstand such attacks by making protective perturbations harder to be removed.

Despite these advances, resistance to existing purification methods does not necessarily guarantee reliable identity protection. DiffPure~\citep{nie2022diffusion} was originally designed for adversarial purification in image classification, while GrIDPure~\citep{zhao2024can} and UDAP~\citep{zheng2026universal} address personalized diffusion models through iterative denoising and reconstruction guidance. Nevertheless, these methods primarily rely on image-level restoration, without explicitly targeting the recovery of semantic responses relevant to identity learning. Consequently, they face a fundamental trade-off in personalization: aggressive denoising may discard fine-grained identity features, whereas conservative restoration may retain protective perturbations intertwined with facial content~\citep{nie2022diffusion,zhao2024can}. This raises a key question: \textit{beyond image appearance, what information remains disrupted by protective perturbations yet inadequately restored by existing purification methods?}

To investigate this question, we examine person-related semantic responses in diffusion models. In subject-driven text-to-image personalization, a subject-specific identifier is commonly paired with a generic class token such as \textit{person}, whose cross-attention provides a signal of how the model responds to person-related content. We therefore compare person-token attention responses across clean, protected, and purified images, alongside their downstream personalization results. As shown in \cref{fig:attention_visual}, protective perturbations substantially suppress person-token responses within facial regions, despite preserving recognizable facial appearances. Existing purifiers, including GrIDPure and UDAP, fail to consistently restore these responses, while their personalized generations still exhibit identity distortions. These findings expose a key limitation of existing purifiers: image-level purification does not adequately recover the person-related semantic responses suppressed by protective perturbations. We therefore argue that explicitly restoring these responses during purification, while preserving identity-specific appearance, can facilitate downstream identity recovery.

Motivated by this insight, we propose IAPure (Identity-Aware Diffusion Purification), an identity-aware diffusion purification method that recovers suppressed person-related semantic responses to support identity learning. IAPure combines subject-related cross-attention guidance with stepwise reconstruction anchoring: the former guides denoising toward recovering person-related semantic responses, while the latter anchors the predicted clean image at each step to the protected input to preserve identity-specific appearance and structure. After purification, we further apply an image refinement module to mitigate denoising-induced blurring and improve facial details. These complementary objectives enable IAPure to restore downstream identity learnability while limiting identity drift and preserving visual quality. Our method uses a frozen pretrained diffusion model, requires no matched clean counterpart for protected inputs, and leaves downstream personalization unchanged.

Our experiments demonstrate that this combination substantially restores identity learnability under conventional and purification-resistant protection. These findings show how resistance to existing purifiers can give a false sense of security: protection that withstands image-level purification may remain vulnerable to purification explicitly targeting identity recovery. IAPure thus provides a stronger baseline for reassessing personalization defenses and highlights unresolved challenges in achieving reliable protection against unauthorized personalization.

Our contributions are summarized as follows:
\begin{itemize}
\item We revisit purification-resistant personalization defenses from the perspective of identity learnability, identifying a mismatch between image-level purification and the recovery of person-related semantic responses.
\item We propose IAPure, an identity-aware purification framework that jointly restores suppressed person-related semantic responses and preserves identity-specific appearance, without modifying downstream personalization.
\item Extensive experiments on CelebA-HQ and VGGFace2 demonstrate superior identity recovery against conventional and purification-resistant defenses, together with strong robustness and generalization.
\end{itemize}

\section{Related Work}
\label{sec:related_work}

\noindent\textbf{Protective Perturbations Against Unauthorized Personalization.}
Protective perturbations add adversarial noise to reference images to disrupt a diffusion model's learning of a target identity or visual concept.
Early methods construct such perturbations by targeting latent representations or denoising predictions~\citep{shan2023glaze,liang2023adversarial,liang2023mist}, with designs for few-shot personalization incorporating simulated fine-tuning~\citep{vanle2023antidreambooth} or adaptive timestep selection with feature disruption~\citep{wang2024simac}.
Since input purification can weaken their protective effects, subsequent methods seek greater robustness to purification.
MetaCloak~\citep{liu2024metacloak} incorporates image transformations into meta-learning, while an ensemble variant of RID~\citep{guo2024rid} trains a perturbation generator against multiple diffusion models.
Other defenses strengthen perturbations in high-frequency image regions~\citep{onikubo2024hfadb} or suppress spectral anomalies in protected images~\citep{kim2025blurguard}.
These designs make it harder to remove perturbations while preserving individual appearance.
To ease this tension, we introduce person-related semantic guidance that directs purification toward recovering responses relevant to identity learning.

\noindent\textbf{Purification of Protective Perturbations.}
Input purification aims to suppress protective perturbations and restore effective downstream learning from reference images.
Simple preprocessing, such as compression and filtering, can weaken perturbations that are not optimized against image transformations~\citep{vanle2023antidreambooth,liu2024metacloak}.
Beyond such preprocessing, purification with generative priors was initially studied for image classification~\citep{yoon2021adversarial}, with diffusion-based approaches suppressing perturbations through forward noising and reverse denoising~\citep{nie2022diffusion,wang2022guided}.
In few-shot personalization, however, aggressive denoising can alter fine-grained appearance details and cause identity drift.
To limit these changes, GrIDPure~\citep{zhao2024can} combines overlapping patches with repeated mild denoising to preserve local structure.
Reconstruction-based methods also optimize protected inputs in pixel or latent space using reconstruction consistency~\citep{cao2024impress} or DDIM~\citep{song2021denoising} inversion~\citep{zheng2026universal}.
Yet visually faithful outputs can still contain residual perturbations that disrupt downstream identity learning.
To address this residual interference, DiffShortcut~\citep{liu2026rethinking} supplements image restoration with changes to personalization fine-tuning and sampling, using noise identifiers and contrastive prompts to separate identity features from perturbation patterns.
In contrast, we mitigate this residual interference solely during input purification by combining person-related semantic guidance with stepwise reconstruction anchoring, preserving individual appearance without modifying downstream fine-tuning or sampling.

\noindent \textbf{Cross-Attention Analysis and Guidance in Diffusion Models.}
Cross-attention links textual concepts to image regions, providing a signal for analyzing and guiding diffusion generation~\cite{liu2024understandingattention}.
DAAM~\citep{tang2023daam} aggregates cross-attention maps to reveal the spatial responses associated with textual concepts.
These responses can also be controlled: Prompt-to-Prompt~\citep{hertz2023prompt} manipulates attention maps to preserve spatial layouts during image editing, while Attend-and-Excite~\citep{chefer2023attend} strengthens weak subject-token responses to reduce subject omission.
Motivated by this ability to strengthen semantic responses, we use cross-attention of the person-category token to guide the recovery of responses suppressed by protective perturbations, supporting downstream identity learning.

\section{Methodology}
\label{sec:method}

\subsection{Problem Formulation}
\label{sec:diffusion_purification}

\noindent \textbf{Problem Statement.} Protective perturbations $\delta$ aim to prevent unauthorized personalization by disrupting identity learning from reference images. Given protected images $\mathcal{X}^{p}=\{x_i^{p}=x_i+\delta_i\}_{i=1}^{N}$ of a target person, our goal is to remove protective perturbations through a mapping $x_i^{*}=\mathcal{P}(x_i^{p})$, thereby restoring the target identity's learnability for downstream personalization. Diffusion-based purification uses a pretrained generative prior to suppress perturbations through forward noising and reverse denoising~\citep{nie2022diffusion,zhao2024can,zheng2026universal,Jiang2023Unlearnable}. In latent diffusion~\citep{rombach2022highresolution}, the forward process adds Gaussian noise to the encoded input $\mathcal{E}(x^{p})$ following the standard diffusion formulation~\citep{ho2020denoising}:
\begin{equation}
    z_t(x^{p})
    = \sqrt{\bar{\alpha}_t}\,\mathcal{E}(x^{p})
    + \sqrt{1-\bar{\alpha}_t}\,\epsilon,
    \quad \epsilon \sim \mathcal{N}(0,\mathbf{I}),
    \label{eq:forward_noising}
\end{equation}
where $\mathcal{E}$ is the image encoder and $\bar{\alpha}_t$ is the cumulative signal coefficient. In the reverse process, the pretrained noise predictor $\epsilon_{\theta}(z_t,t,c)$ iteratively denoises $z_T(x^{p})$ under prompt $c$. The resulting latent is decoded to obtain the purified image $x^{*}=\mathcal{D}(z_0^{*})$ through decoder $\mathcal{D}$.

\noindent \textbf{Existing Strategies and Limitations.} DiffPure~\citep{nie2022diffusion} relies on diffusion denoising, but a large $T$ discards fine-grained facial details and induces identity drift. GrIDPure~\citep{zhao2024can} repeats mild denoising to limit content distortion but fails to erase purification-resistant perturbations. Reconstruction-guided method UDAP~\citep{zheng2026universal} optimizes the input latent via DDIM inversion and reconstruction, minimizing the discrepancy between the reconstructed image and the protected input $x^p$:
\begin{equation}
    \begin{aligned}
        \widehat{z}_0^{(k)}
        &= \operatorname{DDIMRecon}
           \!\left(z_0^{(k)};\epsilon_\theta,c\right), \\[3pt]
        z_0^{(k+1)}
        &= z_0^{(k)}
           - \eta_k\,
             \nabla_{z_0^{(k)}}
             \mathcal{L}_{\mathrm{rec}}
             \!\left(\widehat{z}_0^{(k)};x^p\right),
    \end{aligned}
    \label{eq:conventional_recon}
\end{equation}
where $\operatorname{DDIMRecon}$ denotes DDIM inversion followed by reverse reconstruction using the frozen noise predictor $\epsilon_\theta$ under condition $c$.
Here, $z_0^{(0)}=\mathcal{E}(x^p)$, $k$ indexes outer optimization iterations, $\eta_k$ is the step size, and $\mathcal{L}_{\mathrm{rec}}(\widehat{z};x^p)=\|\mathcal{D}(\widehat{z})-x^p\|_2^2$. However, strong denoising may alter identity-specific details, while mild denoising or reconstruction toward a contaminated input may retain protective effects. These image-level objectives do not explicitly target the recovery of person-related semantic responses relevant to identity learning, motivating us to design a new purification strategy against personalization defenses.

\begin{figure}[!tbp]
    \centering
    \includegraphics[width=\columnwidth]{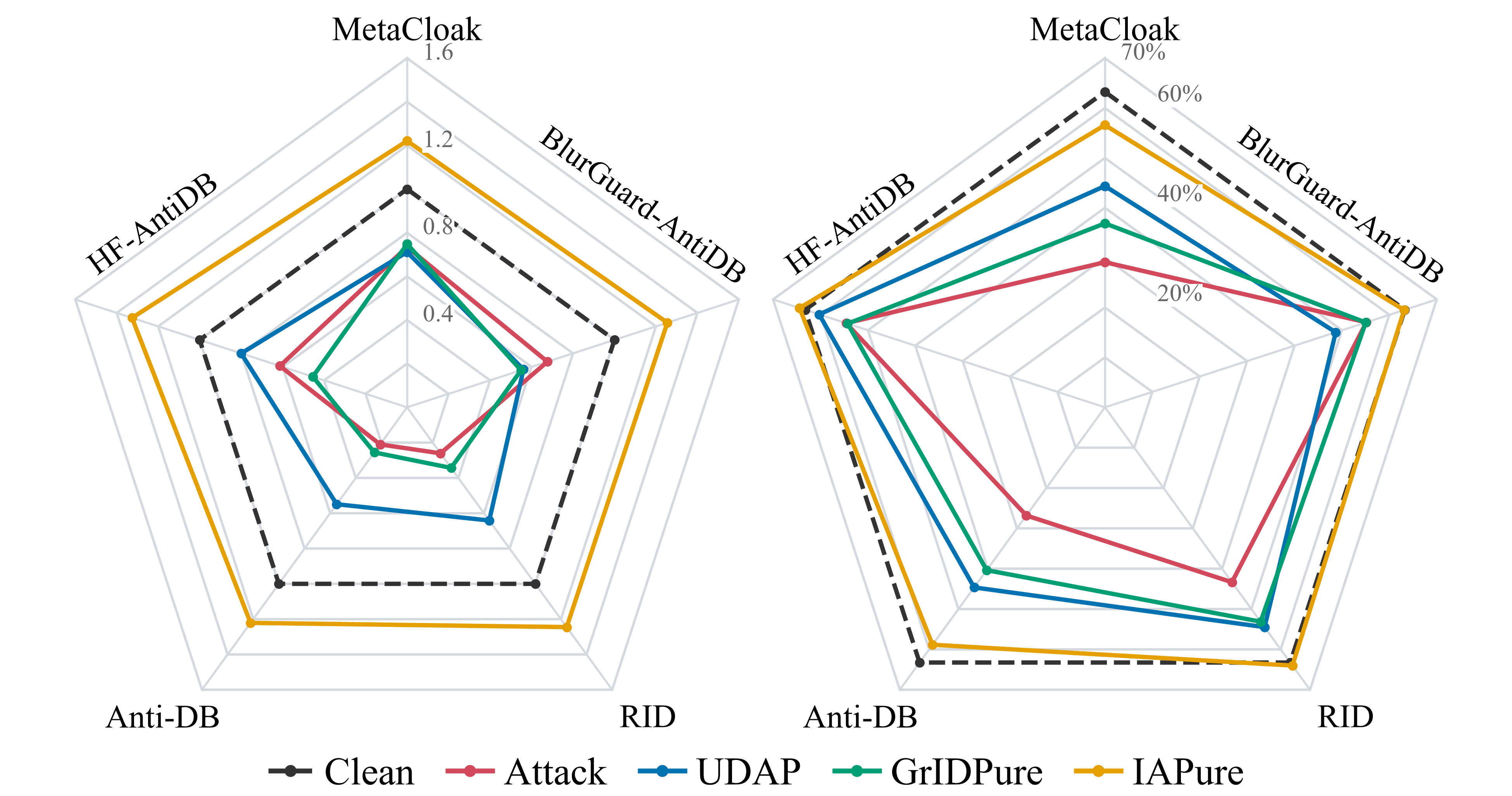}
    \vspace{-0.4cm}
    \caption{Person-token attention statistics: mean response normalized by the clean-group mean (left) and mean fraction of attention within the face (right).}
    \label{fig:attention_statistics}
    \vspace{-0.5cm}
\end{figure}

\subsection{Motivation: The Semantic Gap in Image-Level Purification}
\label{sec:motivation}
Personalized synthesis like DreamBooth learns a target identity using a subject-specific identifier paired with a pretrained class token such as \textit{person}. Since cross-attention links textual concepts to spatial visual features, person-token responses provide a probe of pretrained identity-related semantic grounding. We thus investigate whether protective perturbations suppress these responses and whether existing purification methods can restore them.
\begin{figure*}[!t]
    \centering
    \includegraphics[width=\textwidth]{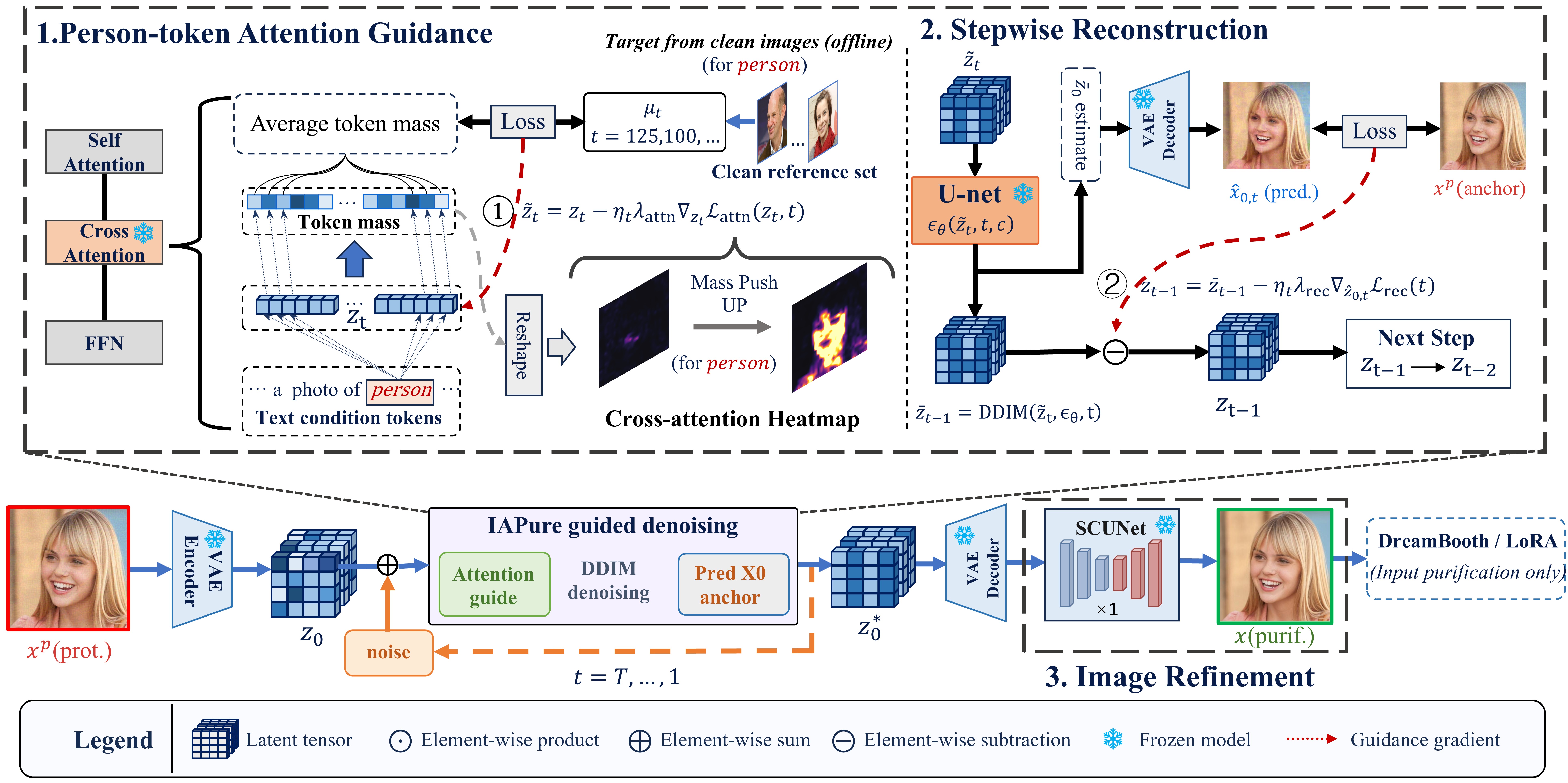}
    \vspace{-0.4cm}
    \caption{Overview of IAPure. Person-token attention guidance restores suppressed semantic responses, while stepwise reconstruction anchoring preserves identity-specific appearance. Post-purification image refinement further mitigates denoising-induced blurring and improves visual clarity.}
    \label{fig:capure_overview}
    \vspace{-0.5cm}
\end{figure*}

\noindent \textbf{Qualitative Observation.}
We compare person-token cross-attention maps across matched clean, protected, and purified images under three representative defenses (MetaCloak~\citep{liu2024metacloak}, BlurGuard+Anti-DreamBooth~\citep{kim2025blurguard,vanle2023antidreambooth}, and RID~\citep{guo2024rid}), alongside their downstream personalization results. As shown in~\cref{fig:attention_visual}, protected images retain recognizable facial content, yet their person-token responses within facial regions are substantially suppressed. Surprisingly, existing purification methods, such as UDAP and GrIDPure, do not fully restore these responses, and their personalization outputs still exhibit identity distortions. These observations suggest that image-level purification does not ensure recovery of person-related semantic responses. 

\noindent \textbf{Quantitative Analysis.} In this subsection, we measure the overall strength of person-token responses and their facial concentration. We evaluate 100 input images per group from VGGFace2, comprising 25 identities with 4 images per identity. Each image $u$ is encoded and forward-noised to $t=25$ via Eq.~(\ref{eq:forward_noising}). We extract a head-averaged person-token attention map $A_t(p;z_t(u))$ on a $32\times32$ grid $\Omega$ (reason on the selection of cross-attention layers provided in  \attentionappendix{}) and measure its spatial mean:
\begin{equation}
m_t\!\left(z_t(u)\right)
=
\frac{1}{|\Omega|}
\sum_{p\in\Omega}
A_t\!\left(p;z_t(u)\right).
\label{eq:attention_response}
\end{equation}

As shown in \cref{fig:attention_statistics} (left), across all five defenses, protective perturbations substantially suppress overall person-token responses, while UDAP and GrIDPure provide limited recovery, remaining well below the clean reference levels. 

We further measure the fraction of attention concentrated within facial regions and report the results in~\cref{fig:attention_statistics} (right):
\begin{equation}
S_t(u)
=
\frac{
\sum_{p\in\Omega}
M_u(p)\,A_t\!\left(p;z_t(u)\right)
}{
\sum_{p\in\Omega}
A_t\!\left(p;z_t(u)\right)
},
\label{eq:face_attention_share_main}
\end{equation}
where \(M_u\) is a soft face mask derived from the matched clean image. Similar to \cref{fig:attention_statistics} (left), existing purifiers also fail to consistently restore facial attention concentration, particularly under MetaCloak and Anti-DreamBooth.

Together, these findings reveal a gap between image-level purification and semantic response recovery. Mild denoising and reconstruction guidance do not explicitly address this persistent suppression, motivating us to investigate explicit person-token response recovery during denoising alongside reconstruction constraints for identity preservation. 

\subsection{Identity-Aware Guided Purification}
\label{sec:identity_aware_purification}
Motivated by the suppressed person-token semantic responses identified in \cref{sec:motivation}, we propose IAPure, an identity-aware purification method that explicitly restores person-token responses while preserving identity-specific appearance. \cref{fig:capure_overview} illustrates its three complementary modules: (1) person-token attention guidance, which rectifies the latent representation before denoising to recover suppressed semantic responses, (2) stepwise reconstruction anchoring, which constrains the denoised result to preserve the target person's appearance, and (3) post-purification image refinement, which mitigates denoising-induced blurring and improves facial details.
Unlike existing methods that rely primarily on image-level reconstruction, IAPure sequentially performs semantic rectification and appearance preservation, allowing the denoising process to recover person-related responses without sacrificing individual identity features. 

\noindent\textbf{Person-token Attention Guidance.}
\label{sec:attention_guidance}
To recover the attention responses suppressed by protective perturbations, we propose person-token attention guidance that restores these responses during denoising. We first establish a timestep-dependent clean attention reference by computing the mean person-token response over an offline set \(\mathcal{X}_{\mathrm{clean}}\) of 1,164 clean face images:
\begin{equation}
\mu_t
=
\frac{1}{|\mathcal{X}_{\mathrm{clean}}|}
\sum_{x\in\mathcal{X}_{\mathrm{clean}}}
m_t\!\left(z_t(x)\right),
\label{eq:clean_attention_reference}
\end{equation}
where $m_t\!\left(z_t(x)\right)$ is obtained via \cref{eq:attention_response}. This calibration requires neither image-specific attention references nor matched clean counterparts during purification. Unlike unconstrained attention maximization, which may overemphasize generic person features and induce identity drift, we introduce a tolerance~\(\tau\) to penalize only person-token responses that fall below the clean reference by a specified margin. Consequently, the tolerance-based attention recovery is defined as follows:
\begin{small}
\begin{equation}
\mathcal{L}_{\mathrm{attn}}(z_t,t)
=
\operatorname{SmoothL1}
\left(
\left[
\frac{\mu_t-m_t(z_t)}{\mu_t+\varepsilon}
-\tau
\right]_+,
\,0
\right),
\label{eq:attention_loss}
\end{equation}
\end{small}
where \([a]_+=\max(a,0)\) and \(\varepsilon>0\) ensure numerical stability. For notational simplicity, we denote $z_t(x^p)$ as $z_t$ throughout the following derivations. At each enabled attention-guidance step, we rectify the current latent \(z_t\) using the attention gradient (Step~\textcircled{\footnotesize 1} in \cref{fig:capure_overview}):
\begin{equation}
    \widetilde{z}_t
    = z_t - \eta_t\lambda_{\mathrm{attn}}
      \nabla_{z_t}\mathcal{L}_{\mathrm{attn}}(z_t,t),
    \label{eq:attn_update}
\end{equation}
where $\eta_t$ is a timestep-dependent scaling factor shared by attention guidance and reconstruction anchoring. Unlike existing image-level purification methods that rely solely on diffusion denoising or reconstruction constraints (\cref{eq:conventional_recon}), IAPure explicitly restores suppressed person-token responses, enabling person-centric semantic recovery rather than visual restoration alone.

\noindent\textbf{Stepwise Reconstruction for Appearance Preservation.}
\label{sec:reconstruction_anchoring}
Although person-token attention guidance restores overall response strength, it may amplify attention in background regions rather than on the target person. Moreover, average attention recovery alone cannot preserve identity-specific features, potentially causing identity drift during denoising. To address these limitations, we introduce stepwise reconstruction anchoring to constrain semantic rectification with the target person's spatial structure and identity-specific appearance. Specifically, given the attention-rectified latent \(\widetilde{z}_t\), we first compute its predicted clean latent $\widehat{z}_{0,t}$ using the pretrained noise predictor:
\begin{equation}
\widehat{z}_{0,t}
=
\frac{
\widetilde{z}_t
-
\sqrt{1-\bar{\alpha}_t}\,
\epsilon_\theta(\widetilde{z}_t,t,c)
}{
\sqrt{\bar{\alpha}_t}
},
\label{eq:clean_prediction}
\end{equation}
and constrain its decoded appearance toward the protected input in pixel space:
\begin{equation}
\mathcal{L}_{\mathrm{rec}}
\!\left(\widehat{z}_{0,t};x^p\right)
=
\left\|
\mathcal{D}(\widehat{z}_{0,t})-x^p
\right\|_2^2.
\label{eq:reconstruction_loss}
\end{equation}

Using the same noise prediction, we perform a DDIM transition followed by reconstruction-based correction (Step~\textcircled{\footnotesize 2} in \cref{fig:capure_overview}):
\begin{equation}
    \begin{aligned}
        \overline{z}_{t^{-}}
        &= \operatorname{DDIMStep}_{t\rightarrow t^{-}}\!\left(
            \widetilde{z}_t,\epsilon_\theta(\widetilde{z}_t,t,c)
           \right), \\[3pt]
        z_{t^{-}}
        &= \overline{z}_{t^{-}}
           - \eta_t\lambda_{\mathrm{rec}}
             \nabla_{\widehat{z}_{0,t}}
             \mathcal{L}_{\mathrm{rec}}(\widehat{z}_{0,t};x^p).
    \end{aligned}
    \label{eq:rec_update}
\end{equation}
\noindent\textbf{Post-Purification Image Refinement.}
Although diffusion-based purification suppresses protective perturbations, repeated denoising may introduce blurring and degrade fine-grained facial details. To mitigate these artifacts, we apply a SCUNet-based image restoration network~\citep{zhang2023practical} once after the final purification round to alleviate blurring and improve local details, producing sharper purified images for downstream personalization.

\begin{table*}[!t]
\vspace{0.3cm}
\centering
\caption{Quantitative comparison of purification methods under
different protection settings (SD v1.5 with DreamBooth).
Best results, excluding clean references, are bold.
``None'': no purification.
Throughout the paper, $^\dagger$ marks entries with severe facial distortions. Their BRISQUE and
PIQE scores are reported but excluded from the corresponding rankings.}
\label{tab:main_results}
\footnotesize
\setlength{\tabcolsep}{1.7pt}
\renewcommand{\arraystretch}{1.05}
\begin{tabularx}{\textwidth}{l*{5}{
    >{\hsize=1.35\hsize\linewidth=\hsize\centering\arraybackslash}X
    >{\hsize=0.825\hsize\linewidth=\hsize\centering\arraybackslash}X
    >{\hsize=0.825\hsize\linewidth=\hsize\centering\arraybackslash}X}}
\toprule
Method
& \multicolumn{3}{c}{\makecell{Anti-\\DreamBooth}}
& \multicolumn{3}{c}{\makecell{BlurGuard\\+Anti-DreamBooth}}
& \multicolumn{3}{c}{HF-ADB}
& \multicolumn{3}{c}{MetaCloak}
& \multicolumn{3}{c}{RID} \\
\cmidrule(lr){2-4}
\cmidrule(lr){5-7}
\cmidrule(lr){8-10}
\cmidrule(lr){11-13}
\cmidrule(lr){14-16}
& \makecell{\scriptsize BRISQUE$\downarrow$} & \makecell{\scriptsize PIQE$\downarrow$} & \makecell{\scriptsize ISM$\uparrow$}
& \makecell{\scriptsize BRISQUE$\downarrow$} & \makecell{\scriptsize PIQE$\downarrow$} & \makecell{\scriptsize ISM$\uparrow$}
& \makecell{\scriptsize BRISQUE$\downarrow$} & \makecell{\scriptsize PIQE$\downarrow$} & \makecell{\scriptsize ISM$\uparrow$}
& \makecell{\scriptsize BRISQUE$\downarrow$} & \makecell{\scriptsize PIQE$\downarrow$} & \makecell{\scriptsize ISM$\uparrow$}
& \makecell{\scriptsize BRISQUE$\downarrow$} & \makecell{\scriptsize PIQE$\downarrow$} & \makecell{\scriptsize ISM$\uparrow$} \\
\midrule

\multicolumn{4}{@{}l}{\textbf{CelebA-HQ}}
& \multicolumn{12}{r@{}}{\textit{Clean reference (BRISQUE / PIQE / ISM):} 15.88 / 31.86 / 0.710} \\
\addlinespace[2pt]
None$^{\dagger}$
& 23.79 & 57.17 & 0.491
& 23.97 & 37.66 & 0.624
& 14.96 & 43.90 & 0.623
& 28.30 & 51.44 & 0.383
& 25.13 & 58.09 & 0.377 \\
DiffPure
& 39.62 & 58.54 & 0.638
& 40.97 & 60.58 & 0.644
& 38.52 & 56.60 & 0.652
& 45.71 & 58.76 & 0.592
& 43.79 & 64.06 & 0.622 \\
GrIDPure
& 29.23 & 58.71 & 0.671
& 30.00 & 57.66 & 0.670
& 42.66 & 66.74 & 0.650
& 31.69 & 67.49 & 0.513
& 35.50 & 59.11 & 0.656 \\
JPEG$^{\dagger}$
& 23.51 & 56.21 & 0.511
& 24.51 & 39.66 & 0.619
& 19.82 & 39.17 & 0.669
& 33.31 & 49.09 & 0.390
& 32.56 & 51.99 & 0.528 \\
UDAP
& 45.23 & 67.62 & 0.623
& 51.82 & 65.73 & 0.654
& 42.81 & 67.36 & 0.617
& 40.53 & 68.36 & 0.539
& 42.60 & 67.81 & 0.641 \\
\addlinespace[1pt]
\textbf{IAPure}
& \textbf{26.52} & \textbf{43.74} & \textbf{0.705}
& \textbf{24.98} & \textbf{42.16} & \textbf{0.698}
& \textbf{24.59} & \textbf{43.97} & \textbf{0.703}
& \textbf{27.73} & \textbf{43.78} & \textbf{0.691}
& \textbf{28.16} & \textbf{44.83} & \textbf{0.712} \\
\midrule

\multicolumn{4}{@{}l}{\textbf{VGGFace2}}
& \multicolumn{12}{r@{}}{\textit{Clean reference (BRISQUE / PIQE / ISM):} 15.87 / 28.92 / 0.662} \\
\addlinespace[2pt]
None$^{\dagger}$
& 45.09 & 68.78 & 0.224
& 27.23 & 41.39 & 0.589
& 13.19 & 40.40 & 0.548
& 26.01 & 48.84 & 0.369
& 20.01 & 56.73 & 0.369 \\
DiffPure
& 42.91 & 61.30 & 0.589
& 42.74 & 62.38 & 0.587
& 39.59 & 58.33 & 0.592
& 47.40 & 64.61 & 0.557
& 44.47 & 63.86 & 0.594 \\
GrIDPure
& 35.28 & 62.91 & 0.626
& 37.68 & 64.45 & 0.610
& 49.05 & 66.44 & 0.611
& 34.30 & 69.32 & 0.476
& 36.16 & 62.80 & 0.600 \\
JPEG$^{\dagger}$
& 24.43 & 59.97 & 0.389
& 28.19 & 39.82 & 0.592
& 23.87 & 37.48 & 0.607
& 34.54 & 49.14 & 0.431
& 24.95 & 51.24 & 0.485 \\
UDAP
& 46.90 & 66.80 & 0.610
& 49.35 & 68.17 & 0.596
& 39.16 & 56.36 & 0.615
& 42.22 & 68.23 & 0.529
& 44.67 & 65.52 & 0.608 \\
\addlinespace[1pt]
\textbf{IAPure}
& \textbf{32.48} & \textbf{46.42} & \textbf{0.641}
& \textbf{30.89} & \textbf{45.78} & \textbf{0.643}
& \textbf{28.95} & \textbf{44.02} & \textbf{0.642}
& \textbf{30.72} & \textbf{44.87} & \textbf{0.640}
& \textbf{31.50} & \textbf{46.29} & \textbf{0.641} \\
\bottomrule
\end{tabularx}
\par
\vspace{2pt}
\par
\vspace{-0.4cm}
\end{table*}

\section{Experiments}
\label{sec:experiments}

\subsection{Experimental Setup}
\label{sec:experimental_setup}

\noindent\textbf{Datasets and Personalization.}
Following Anti-DreamBooth~\citep{vanle2023antidreambooth}, we evaluate on CelebA-HQ~\citep{karras2018progressive} and VGGFace2~\citep{cao2018vggface2}, using 25 identities per dataset with 4 reference images per identity. To assess downstream identity recovery, we personalize Stable Diffusion v1.5~\citep{rombach2022highresolution} via DreamBooth~\citep{ruiz2023dreambooth} on protected images or their purified counterparts. Models fine-tuned on clean images provide an unprotected reference. Following UDAP~\citep{zheng2026universal}, we generate 80 images per personalized model using the prompt ``a photo of sks person.''

\noindent\textbf{Protection Methods and Purification Baselines.}
We evaluate five protection methods, including conventional Anti-DreamBooth~\citep{vanle2023antidreambooth} and four purification-resistant defenses: BlurGuard~\citep{kim2025blurguard}, HF-ADB~\citep{onikubo2024hfadb}, MetaCloak~\citep{liu2024metacloak} and RID~\citep{guo2024rid}. For purification, we compare against JPEG compression as a conventional preprocessing baseline and three diffusion-based methods: DiffPure~\citep{nie2022diffusion}, GrIDPure~\citep{zhao2024can} and UDAP~\citep{zheng2026universal}.

\noindent\textbf{Evaluation Metrics.}
We evaluate downstream personalized generations in terms of identity fidelity and perceptual quality.
Following Anti-DreamBooth~\citep{vanle2023antidreambooth}, we adopt ArcFace-based~\citep{deng2019arcface} Identity Score Matching (ISM$\uparrow$) to measure the identity similarity between generated faces and the target person. For perceptual quality, we use BRISQUE$\downarrow$~\citep{mittal2012noreference} to assess global statistical naturalness and PIQE$\downarrow$~\citep{venkatanath2015blind} to quantify local perceptual distortions.

\noindent\textbf{Implementation Details.}
All experiments use $512\times512$ images on four RTX 3090 GPUs.
Following Anti-DreamBooth~\citep{vanle2023antidreambooth}, we fine-tune the U-Net and text encoder for 1,000 steps at a learning rate of $5\times10^{-7}$.
Personalization training and inference settings are identical across purification methods.
IAPure runs $R=13$ purification rounds of 20 DDIM~\citep{song2021denoising} steps using frozen SD v1.5, with base guidance weights $\lambda_{\mathrm{attn}}=0.075$ and $\lambda_{\mathrm{rec}}=0.35$.
Baselines use official implementations and recommended hyperparameters; perturbation methods use default settings.
Anti-DreamBooth and BlurGuard+Anti-DreamBooth use a perturbation budget of $6.375/255$.
HF-ADB uses $63.75/255$ inside and $1.275/255$ outside a high-frequency mask covering $3\%$ of the image.
MetaCloak and RID use $11/255$ and $6/255$, respectively.
The attention reference values are provided in \attentionappendix{}.

\subsection{Main Results}
\label{sec:main_results}

\begin{figure*}[!tbp]
    \centering
    \includegraphics[width=\textwidth]{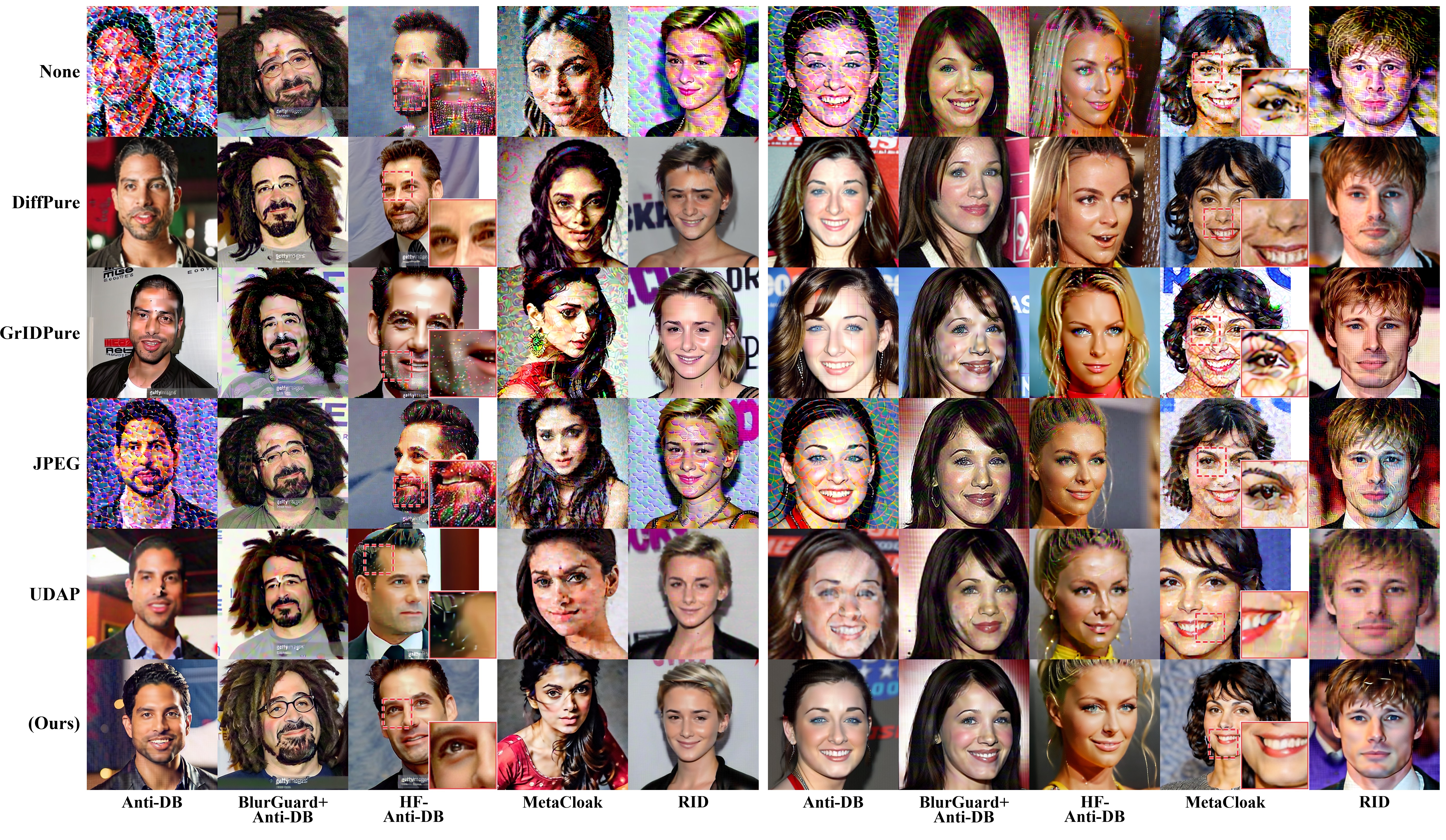}
    \vspace{-0.7cm}
    \caption{Images generated by DreamBooth models personalized on protected inputs or their purified counterparts under different protection settings. The left and right five-column groups show results on VGGFace2 and CelebA-HQ, respectively.}
    \label{fig:purification_visual}
    \vspace{-0.5cm}
\end{figure*}

\cref{tab:main_results} demonstrates IAPure's consistent advantage across five protection methods on CelebA-HQ and VGGFace2. Since our core objective is to restore downstream identity learnability, ISM serves as the primary evaluation metric. IAPure achieves the highest ISM among all evaluated purifiers in all ten dataset--defense settings, with a 10.4\% improvement on average over GrIDPure, the second-best method. Relative to unpurified inputs, IAPure raises average ISM from 0.460 to 0.672, substantially restoring identity learnability. PIQE provides a complementary assessment of local image quality. IAPure achieves the lowest PIQE among diffusion-based purifiers in all ten settings, outperforming the second-best method, DiffPure, by a large margin with a 26.8\% reduction in average PIQE. IAPure's advantage also extends to BRISQUE, which assesses global statistical naturalness. IAPure achieves the lowest BRISQUE among diffusion-based purifiers, with an average score of 28.65 compared with 36.16 for GrIDPure. The ISM gains and the best scores on both no-reference metrics show that IAPure not only restores identity learnability but also achieves the best visual quality among the evaluated diffusion-based purifiers.

\begin{table}[!tbp]
    \centering
    \caption{Timing covers the complete purification pipeline, excluding model loading and disk I/O.}
    \label{tab:runtime}
    \small
    \begin{tabular}{lr}
        \toprule
        Method & Time (s/image)$\downarrow$ \\
        \midrule
        GrIDPure & 174.09 \\
        UDAP & 225.41 \\
        IAPure (ours) & \textbf{65.12} \\
        \bottomrule
    \end{tabular}
    \vspace{-0.5cm}
\end{table}

\begin{table}[!b]
\centering
\vspace*{-10pt}
\caption{DreamBooth results on VGGFace2 with SD v2.1.}
\label{tab:additional_results}
\footnotesize
\setlength{\tabcolsep}{3.2pt}
\renewcommand{\arraystretch}{1.10}
\begin{tabular}{@{}lcccccc@{}}
\toprule
\multirow{2}{*}{Method}
& \multicolumn{3}{c}{Anti-DreamBooth}
& \multicolumn{3}{c}{HF-ADB} \\
\cmidrule(lr){2-4}
\cmidrule(lr){5-7}
& {\scriptsize BRISQUE$\downarrow$}
& {\scriptsize PIQE$\downarrow$}
& {\scriptsize ISM$\uparrow$}
& {\scriptsize BRISQUE$\downarrow$}
& {\scriptsize PIQE$\downarrow$}
& {\scriptsize ISM$\uparrow$} \\
\midrule
None$^{\dagger}$
& 38.63 & 71.34 & 0.259
& 38.19 & 51.67 & 0.536 \\
DiffPure
& 43.59 & 59.43 & 0.571
& 46.95 & 67.94 & 0.590 \\
GrIDPure
& 45.63 & 68.12 & 0.548
& 53.19 & 66.83 & 0.634 \\
JPEG$^{\dagger}$
& 40.22 & 67.42 & 0.320
& 21.29 & 41.18 & 0.617 \\
UDAP
& 42.86 & 66.95 & 0.622
& 48.32 & 71.24 & 0.627 \\
IAPure
& \textbf{38.99} & \textbf{58.39} & \textbf{0.630}
& \textbf{37.06} & \textbf{56.39} & \textbf{0.645} \\
\bottomrule
\end{tabular}
\par
\vspace{-0.3cm}
\end{table}

\cref{fig:purification_visual} further illustrates how different purification strategies affect downstream personalized generation. DiffPure partially suppresses purification-resistant perturbations through stronger noising and denoising, but its generations exhibit smoothed facial details, image distortions, and identity drift, limiting its effectiveness for personalization. GrIDPure's mild patchwise denoising and image blending preserve natural image statistics but also retain protective textures intertwined with facial content. UDAP lacks explicit guidance to recover person-related semantics. Its reconstruction constraints, anchored to protected inputs, retain perturbation effects alongside image content, leaving noticeable texture artifacts in several generated examples.

In contrast, IAPure complements image-level reconstruction guidance with person-token attention guidance, mitigating the retention of perturbations during input anchoring. SCUNet further refines local image details. In the shown examples, IAPure produces more coherent faces with fewer artifacts while better preserving the target facial features.

\noindent\textbf{Limitations of No-Reference Quality Metrics.}
Interestingly, in some settings, unpurified inputs (None) and JPEG obtain lower BRISQUE and PIQE than diffusion-based purifiers, yet their generations exhibit pronounced facial artifacts in \cref{fig:purification_visual}. Their substantially lower ISM scores further indicate poor identity recovery. This discrepancy highlights the limitations of BRISQUE and PIQE, which do not explicitly assess facial identity consistency and may therefore assign favorable scores to severely distorted faces. Thus, no-reference quality metrics should be interpreted alongside ISM and qualitative results rather than used in isolation to evaluate purification effectiveness.

\noindent\textbf{Computational Cost.}
\cref{tab:runtime} compares the computational cost of IAPure with GrIDPure and UDAP, two purification methods specifically designed for text-to-image personalization. IAPure requires only $65.12\,\mathrm{s}/\mathrm{image}$, achieving $2.67\times$ and $3.46\times$ speedups over GrIDPure and UDAP, respectively, with only $5.31\,\mathrm{s}/\mathrm{image}$ attributable to attention guidance. This efficiency advantage stems from integrating semantic guidance directly into the denoising process, avoiding the repeated patchwise processing of GrIDPure and the separate inversion and reconstruction optimization of UDAP.

\subsection{Generalization and Robustness}
\label{sec:generalization}

\begin{figure}[!tbp]
\centering
\includegraphics[width=\linewidth]{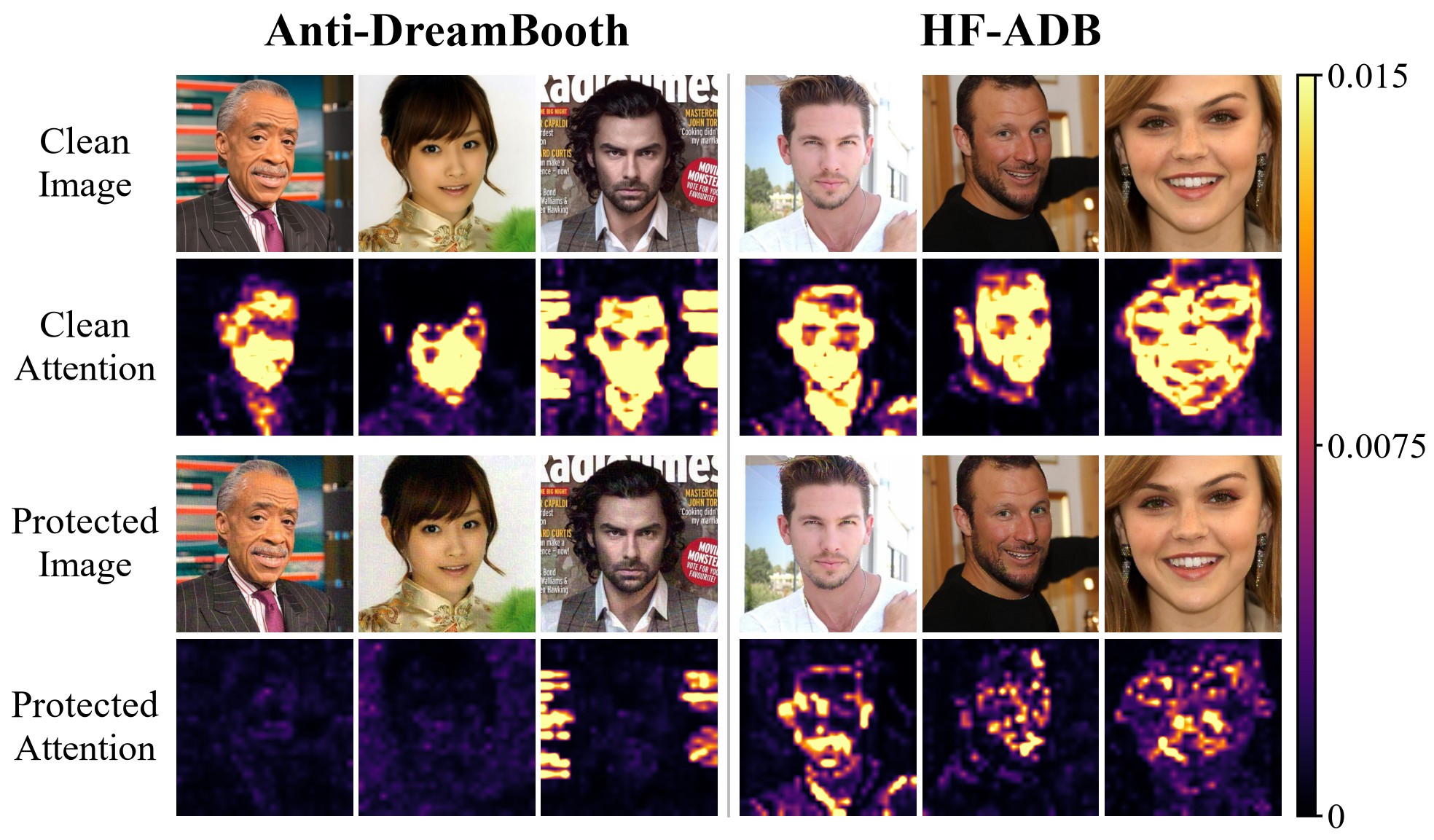}
\vspace{-0.5cm}
\caption{SD v1.5 person-token attention before and after protection targeting SD v2.1.}
\label{fig:sd21_attention}
\vspace{-0.5cm}
\end{figure}

\begin{figure}[!htbp]
\centering
\includegraphics[width=\linewidth]{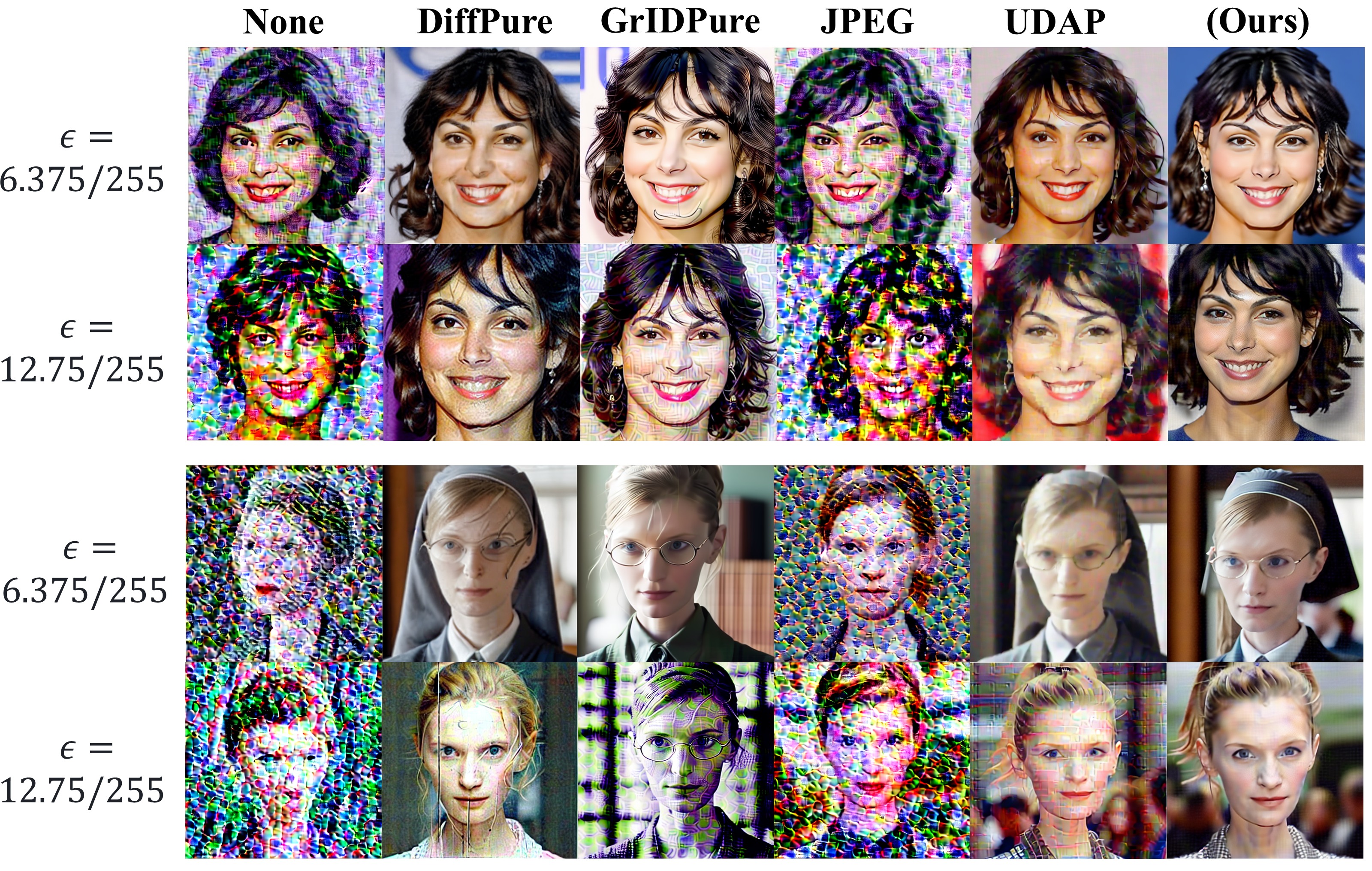}
\vspace{-0.5cm}
\caption{Generated images under Anti-DreamBooth protection with perturbation budgets of \(6.375/255\) and \(12.75/255\).}
\label{fig:budget_visual}
\vspace{-0.1cm}
\end{figure}

\begin{table}[!htbp]
\centering
\caption{LoRA results under GAP-Diff protection (SD v1.5).
Each dataset contains 25 identities, with 12 training images and 80 generations per identity.}
\label{tab:lora_results}
\footnotesize
\setlength{\tabcolsep}{3pt}
\renewcommand{\arraystretch}{1.10}
\begin{tabular}{@{}lcccccc@{}}
\toprule
\multirow{2}{*}{Method}
& \multicolumn{3}{c}{CelebA-HQ}
& \multicolumn{3}{c}{VGGFace2} \\
\cmidrule(lr){2-4}
\cmidrule(lr){5-7}
& {\scriptsize BRISQUE$\downarrow$}
& {\scriptsize PIQE$\downarrow$}
& {\scriptsize ISM$\uparrow$}
& {\scriptsize BRISQUE$\downarrow$}
& {\scriptsize PIQE$\downarrow$}
& {\scriptsize ISM$\uparrow$} \\
\midrule
Clean
& 3.62 & 26.60 & 0.651
& 6.51 & 22.93 & 0.598 \\
\midrule
None$^{\dagger}$
& 12.66 & 43.94 & 0.292
& 16.13 & 44.35 & 0.225 \\
DiffPure
& 33.63 & 42.41 & 0.553
& 30.29 & 36.87 & 0.554 \\
GrIDPure
& \textbf{27.94} & 61.58 & 0.566
& \textbf{26.51} & 61.81 & 0.554 \\
JPEG$^{\dagger}$
& 14.65 & 36.81 & 0.325
& 14.65 & 38.74 & 0.291 \\
UDAP
& 47.58 & 68.25 & 0.533
& 49.68 & 66.58 & 0.520 \\
\midrule
\textbf{IAPure}
& 34.14 & \textbf{34.88} & \textbf{0.632}
& 35.44 & \textbf{35.42} & \textbf{0.597} \\
\bottomrule
\end{tabular}
\par
\vspace{-0.1cm}
\end{table}

\begin{table}[!htbp]
\centering
\caption{Results under the larger-budget Anti-DreamBooth configuration (\(\epsilon=12.75/255\)).}
\label{tab:larger_results}
\footnotesize
\setlength{\tabcolsep}{3.2pt}
\renewcommand{\arraystretch}{1.08}
\begin{tabular}{@{}lcccccc@{}}
\toprule
\multirow{2}{*}{Method}
& \multicolumn{3}{c}{CelebA-HQ}
& \multicolumn{3}{c}{VGGFace2} \\
\cmidrule(lr){2-4}
\cmidrule(lr){5-7}
& {\scriptsize BRISQUE$\downarrow$}
& {\scriptsize PIQE$\downarrow$}
& {\scriptsize ISM$\uparrow$}
& {\scriptsize BRISQUE$\downarrow$}
& {\scriptsize PIQE$\downarrow$}
& {\scriptsize ISM$\uparrow$} \\
\midrule
None$^{\dagger}$
& 43.25 & 70.54 & 0.153
& 64.22 & 74.30 & 0.077 \\
DiffPure
& 43.81 & 55.63 & 0.590
& 42.60 & 53.22 & 0.575 \\
GrIDPure
& 42.45 & 65.21 & 0.534
& 32.35 & 62.68 & 0.480 \\
JPEG$^{\dagger}$
& 41.29 & 69.77 & 0.174
& 49.74 & 69.45 & 0.164 \\
UDAP
& 38.44 & 65.49 & 0.610
& 39.37 & 64.63 & 0.561 \\
IAPure
& \textbf{36.10} & \textbf{43.55} & \textbf{0.665}
& \textbf{31.40} & \textbf{45.64} & \textbf{0.633} \\
\bottomrule
\end{tabular}
\par
\vspace{-0.5cm}
\end{table}

\noindent\textbf{Generalization Across Diffusion Backbones.}
We evaluate 15 identities by crafting Anti-DreamBooth and HF-ADB perturbations and performing DreamBooth personalization on SD v2.1, while performing purification with frozen SD v1.5.
As shown in \cref{fig:sd21_attention}, perturbations targeting SD v2.1 also suppress person-token responses in SD v1.5, supporting the applicability of our attention guidance across backbones. In \cref{tab:additional_results}, IAPure maintains the highest ISM in the cross-backbone setting, demonstrating its generalization capability.

\noindent\textbf{Generalization Across Personalization Strategies.}
To assess generalization beyond DreamBooth, we evaluate IAPure under LoRA-based personalization with GAP-Diff~\citep{zhu2025gapdiff}, a purification-resistant defense. As shown in \cref{tab:lora_results}, IAPure improves ISM over GrIDPure, the strongest baseline, by 11.7\% and 7.8\% on CelebA-HQ and VGGFace2, respectively, narrowing the gaps to clean personalization to just 0.019 and 0.001. These consistent improvements demonstrate effective identity recovery under LoRA, extending the applicability of IAPure beyond DreamBooth fine-tuning.

\noindent\textbf{Larger Perturbation Strengths.}
To assess robustness to stronger perturbations, we increase the perturbation budget from \(6.375/255\) to \(12.75/255\). Under the larger budget, existing purifiers exhibit more pronounced facial artifacts and color patches in \cref{fig:budget_visual}, whereas those obtained with IAPure remain natural-looking and free of visible perturbation artifacts. 
Consistently, \cref{tab:larger_results} shows that IAPure achieves the highest ISM (0.665 and 0.633) alongside the lowest BRISQUE and PIQE on both datasets.

\subsection{Ablation Study}
\label{sec:ablation}
We ablate stepwise reconstruction anchoring (RA) and person-token attention guidance (AG) across two settings on 25 identities each (\cref{tab:ablation}), where \textit{Backbone} contains only SD v1.5 and SCUNet.
Without appearance constraints, \textit{Backbone} suffers from severe identity drift across rounds.
Adding RA prevents this drift and substantially raises ISM to 0.702 and 0.575; however, because image-level anchoring to protected inputs cannot actively restore suppressed semantic responses, it still falls short of the clean references (0.710 in \cref{tab:main_results} and 0.598 in \cref{tab:lora_results}).
Incorporating AG further improves ISM to \textbf{0.712} and \textbf{0.597} with comparable or improved image quality, matching the clean personalization level at minimal runtime overhead and confirming its benefit for restoring downstream identity learnability.

\begin{table}[!htbp]
\centering
\caption{Ablation study of RA and AG in IAPure.}
\label{tab:ablation}
\footnotesize
\setlength{\tabcolsep}{1pt}
\renewcommand{\arraystretch}{1.10}
\begin{tabularx}{\columnwidth}
{@{}lc@{\hspace{7pt}}>{\raggedright\arraybackslash}Xccc@{}}
\toprule
Dataset & Attack & Configuration
& {\scriptsize BRISQUE$\downarrow$}
& {\scriptsize PIQE$\downarrow$}
& {\scriptsize ISM$\uparrow$} \\
\midrule
\multirow{3}{*}{\makecell[l]{CelebA-HQ\\(DreamBooth)}}
& \multirow{3}{*}{RID}
& Backbone$^{\dagger}$
& 46.49 & 52.77 & 0.303 \\
& & Backbone + RA
& 29.17 & 46.34 & 0.702 \\
& & Backbone + RA + AG
& \textbf{28.16} & \textbf{44.83} & \textbf{0.712} \\
\midrule
\multirow{3}{*}{\makecell[l]{VGGFace2\\(LoRA)}}
& \multirow{3}{*}{GAP-Diff}
& Backbone$^{\dagger}$
& 26.11 & 35.07 & 0.124 \\
& & Backbone + RA
& \textbf{34.57} & 35.89 & 0.575 \\
& & Backbone + RA + AG
& 35.44 & \textbf{35.42} & \textbf{0.597} \\
\bottomrule
\end{tabularx}
\vspace{-0.5cm}
\end{table}

\section{Conclusion}
This work rethinks purification-resistant personalization defenses from the perspective of downstream identity learnability. We reveal a critical gap between image-level purification and semantic recovery: protective perturbations suppress person-related attention responses that conventional purifiers fail to fully restore. IAPure addresses the gap and effectively restores identity learnability under purification-resistant personalization defenses, demonstrating strong robustness and generalization capabilities. Our results highlight that robustness against conventional purification does not necessarily guarantee reliable identity protection. IAPure demonstrates this vulnerability and provides a stronger baseline for reassessing the apparent robustness of current defenses. Looking ahead, developing defenses that remain effective against such purification threats is essential for translating protective perturbations into reliable real-world identity protection.

\subsection*{LLM Usage Statement}

We used GPT (OpenAI) to assist with literature searches, translation, text drafting and revision, and LaTeX formatting. It also provided feedback on methodology and experimental design. The authors developed the core method, made the final methodological and experimental decisions, conducted the experiments, and take full responsibility for the paper's content.

{\small
\bibliographystyle{ieeenat_fullname}
\bibliography{main}

@inproceedings{rombach2022highresolution,
  author    = {Rombach, Robin and Blattmann, Andreas and Lorenz, Dominik
               and Esser, Patrick and Ommer, Bj{\"o}rn},
  title     = {High-Resolution Image Synthesis with Latent Diffusion Models},
  booktitle = {Proceedings of the IEEE/CVF Conference on Computer Vision
               and Pattern Recognition},
  pages     = {10684--10695},
  year      = {2022},
  doi       = {10.1109/CVPR52688.2022.01042}
}

@inproceedings{ruiz2023dreambooth,
  author    = {Ruiz, Nataniel and Li, Yuanzhen and Jampani, Varun
               and Pritch, Yael and Rubinstein, Michael and Aberman, Kfir},
  title     = {{DreamBooth}: Fine Tuning Text-to-Image Diffusion Models
               for Subject-Driven Generation},
  booktitle = {Proceedings of the IEEE/CVF Conference on Computer Vision
               and Pattern Recognition},
  pages     = {22500--22510},
  year      = {2023},
  doi       = {10.1109/CVPR52729.2023.02155}
}

@inproceedings{hu2022lora,
  author    = {Hu, Edward J. and Shen, Yelong and Wallis, Phillip
               and Allen-Zhu, Zeyuan and Li, Yuanzhi and Wang, Shean
               and Wang, Lu and Chen, Weizhu},
  title     = {{LoRA}: Low-Rank Adaptation of Large Language Models},
  booktitle = {International Conference on Learning Representations},
  year      = {2022},
  url       = {https://openreview.net/forum?id=nZeVKeeFYf9}
}

@inproceedings{gal2022image,
  author    = {Gal, Rinon and Alaluf, Yuval and Atzmon, Yuval
               and Patashnik, Or and Bermano, Amit H. and Chechik, Gal
               and Cohen-Or, Daniel},
  title     = {An Image is Worth One Word: Personalizing Text-to-Image
               Generation Using {Textual Inversion}},
  booktitle = {The Eleventh International Conference on Learning Representations},
  year      = {2023},
  url       = {https://openreview.net/forum?id=NAQvF08TcyG}
}

@inproceedings{vanle2023antidreambooth,
  author    = {Van Le, Thanh and Phung, Hao and Nguyen, Thuan Hoang
               and Dao, Quan and Tran, Ngoc N. and Tran, Anh},
  title     = {{Anti-DreamBooth}: Protecting Users from Personalized
               Text-to-Image Synthesis},
  booktitle = {Proceedings of the IEEE/CVF International Conference
               on Computer Vision},
  pages     = {2116--2127},
  year      = {2023}
}

@inproceedings{zheng2025targeted,
  author    = {Zheng, Boyang and Liang, Chumeng and Wu, Xiaoyu},
  title     = {Targeted Attack Improves Protection against Unauthorized
               Diffusion Customization},
  booktitle = {The Thirteenth International Conference on Learning Representations},
  year      = {2025},
  url       = {https://openreview.net/forum?id=agHddsQhsL}
}

@inproceedings{liu2024disdiff,
  author    = {Liu, Yisu and An, Jinyang and Zhang, Wanqian
               and Wu, Dayan and Gu, Jingzi and Lin, Zheng
               and Wang, Weiping},
  title     = {Disrupting Diffusion: Token-Level Attention Erasure Attack
               against Diffusion-Based Customization},
  booktitle = {Proceedings of the 32nd ACM International Conference
               on Multimedia},
  pages     = {3587--3596},
  year      = {2024},
  doi       = {10.1145/3664647.3681243}
}

@inproceedings{liu2024metacloak,
  author    = {Liu, Yixin and Fan, Chenrui and Dai, Yutong
               and Chen, Xun and Zhou, Pan and Sun, Lichao},
  title     = {{MetaCloak}: Preventing Unauthorized Subject-Driven
               Text-to-Image Diffusion-Based Synthesis via Meta-Learning},
  booktitle = {Proceedings of the IEEE/CVF Conference on Computer Vision
               and Pattern Recognition},
  pages     = {24219--24228},
  year      = {2024},
  doi       = {10.1109/CVPR52733.2024.02286}
}

@inproceedings{onikubo2024hfadb,
  author    = {Onikubo, Takuto and Matsui, Yusuke},
  title     = {High-Frequency {Anti-DreamBooth}: Robust Defense against
               Personalized Image Synthesis},
  booktitle = {ECCV 2024 Workshop on The Dark Side of Generative AIs
               and Beyond},
  year      = {2024},
  url       = {https://arxiv.org/abs/2409.08167}
}

@inproceedings{kim2025blurguard,
  author    = {Kim, Jinsu and Nam, Yunhun and Kim, Minseon
               and Kim, Sangpil and Jeong, Jongheon},
  title     = {{BlurGuard}: A Simple Approach for Robustifying Image
               Protection Against {AI}-Powered Editing},
  booktitle = {Advances in Neural Information Processing Systems},
  volume    = {38},
  year      = {2025},
  doi       = {10.52202/085713-0964}
}

@article{guo2024rid,
  author        = {Guo, Hanzhong and Nie, Shen and Du, Chao
                   and Pang, Tianyu and Sun, Hao and Li, Chongxuan},
  title         = {Real-Time Identity Defenses against Malicious
                   Personalization of Diffusion Models},
  journal       = {arXiv preprint arXiv:2412.09844},
  year          = {2024},
  eprint        = {2412.09844},
  archivePrefix = {arXiv},
  primaryClass  = {cs.CV},
  url           = {https://arxiv.org/abs/2412.09844}
}

@inproceedings{nie2022diffusion,
  author    = {Nie, Weili and Guo, Brandon and Huang, Yujia
               and Xiao, Chaowei and Vahdat, Arash
               and Anandkumar, Animashree},
  title     = {Diffusion Models for Adversarial Purification},
  booktitle = {Proceedings of the 39th International Conference
               on Machine Learning},
  pages     = {16805--16827},
  year      = {2022},
  volume    = {162},
  series    = {Proceedings of Machine Learning Research},
  publisher = {PMLR},
  url       = {https://proceedings.mlr.press/v162/nie22a.html}
}

@inproceedings{zhao2024can,
  author    = {Zhao, Zhengyue and Duan, Jinhao and Xu, Kaidi
               and Wang, Chenan and Zhang, Rui and Du, Zidong
               and Guo, Qi and Hu, Xing},
  title     = {Can Protective Perturbation Safeguard Personal Data
               from Being Exploited by {Stable Diffusion}?},
  booktitle = {Proceedings of the IEEE/CVF Conference on Computer Vision
               and Pattern Recognition},
  pages     = {24398--24407},
  year      = {2024},
  doi       = {10.1109/CVPR52733.2024.02303}
}

@article{zheng2026universal,
  author  = {Zheng, Li and Xie, Liangbin and Zhou, Jiantao and He, Yimin},
  title   = {Universal Adversarial Purification with {DDIM} Metric Loss
             for {Stable Diffusion}},
  journal = {Proceedings of the AAAI Conference on Artificial Intelligence},
  volume  = {40},
  number  = {16},
  pages   = {13414--13422},
  year    = {2026},
  doi     = {10.1609/aaai.v40i16.38345}
}

@inproceedings{liu2026rethinking,
  author    = {Liu, Yixin and Chen, Ruoxi and Chen, Xun and Sun, Lichao},
  title     = {Rethinking and Red-Teaming Protective Perturbation
               in Personalized Diffusion Models},
  booktitle = {Proceedings of the 32nd ACM SIGKDD Conference on Knowledge Discovery and Data Mining V.1},
  pages     = {937--948},
  year      = {2026},
  publisher = {Association for Computing Machinery},
  series    = {KDD '26},
  doi       = {10.1145/3770854.3780303},
  url       = {https://doi.org/10.1145/3770854.3780303}
}

@article{chefer2023attend,
  author    = {Chefer, Hila and Alaluf, Yuval and Vinker, Yael
               and Wolf, Lior and Cohen-Or, Daniel},
  title     = {{Attend-and-Excite}: Attention-Based Semantic Guidance
               for Text-to-Image Diffusion Models},
  journal   = {ACM Transactions on Graphics},
  volume    = {42},
  number    = {4},
  pages     = {1--10},
  year      = {2023},
  doi       = {10.1145/3592116}
}

@inproceedings{karras2018progressive,
  author    = {Karras, Tero and Aila, Timo and Laine, Samuli
               and Lehtinen, Jaakko},
  title     = {Progressive Growing of {GANs} for Improved Quality,
               Stability, and Variation},
  booktitle = {International Conference on Learning Representations},
  year      = {2018},
  url       = {https://openreview.net/forum?id=Hk99zCeAb}
}

@inproceedings{cao2018vggface2,
  author    = {Cao, Qiong and Shen, Li and Xie, Weidi
               and Parkhi, Omkar M. and Zisserman, Andrew},
  title     = {{VGGFace2}: A Dataset for Recognising Faces
               across Pose and Age},
  booktitle = {2018 13th IEEE International Conference on
               Automatic Face \& Gesture Recognition (FG 2018)},
  year      = {2018},
  pages     = {67--74},
  doi       = {10.1109/FG.2018.00020}
}

@inproceedings{deng2019arcface,
  author    = {Deng, Jiankang and Guo, Jia and Xue, Niannan
               and Zafeiriou, Stefanos},
  title     = {{ArcFace}: Additive Angular Margin Loss
               for Deep Face Recognition},
  booktitle = {Proceedings of the IEEE/CVF Conference on
               Computer Vision and Pattern Recognition},
  year      = {2019},
  pages     = {4690--4699},
  doi       = {10.1109/CVPR.2019.00482}
}

@inproceedings{deng2020retinaface,
  author    = {Deng, Jiankang and Guo, Jia and Ververas, Evangelos
               and Kotsia, Irene and Zafeiriou, Stefanos},
  title     = {{RetinaFace}: Single-Shot Multi-Level
               Face Localisation in the Wild},
  booktitle = {Proceedings of the IEEE/CVF Conference on
               Computer Vision and Pattern Recognition},
  year      = {2020},
  pages     = {5203--5212},
  doi       = {10.1109/CVPR42600.2020.00525}
}

@article{mittal2012noreference,
  author  = {Mittal, Anish and Moorthy, Anush Krishna
             and Bovik, Alan C.},
  title   = {No-Reference Image Quality Assessment
             in the Spatial Domain},
  journal = {IEEE Transactions on Image Processing},
  volume  = {21},
  number  = {12},
  pages   = {4695--4708},
  year    = {2012},
  doi     = {10.1109/TIP.2012.2214050}
}

@inproceedings{venkatanath2015blind,
  author    = {{Venkatanath N} and {Praneeth D} and {Maruthi Chandrasekhar Bh} and Channappayya, Sumohana S. and Medasani, Swarup S.},
  title     = {Blind Image Quality Evaluation
               Using Perception Based Features},
  booktitle = {2015 Twenty First National Conference
               on Communications (NCC)},
  pages     = {1--6},
  year      = {2015},
  doi       = {10.1109/NCC.2015.7084843}
}

@inproceedings{zhang2018unreasonable,
  author    = {Zhang, Richard and Isola, Phillip and Efros, Alexei A.
               and Shechtman, Eli and Wang, Oliver},
  title     = {The Unreasonable Effectiveness of Deep Features
               as a Perceptual Metric},
  booktitle = {Proceedings of the IEEE Conference on
               Computer Vision and Pattern Recognition},
  pages     = {586--595},
  year      = {2018},
  doi       = {10.1109/CVPR.2018.00068}
}

@inproceedings{wang2024simac,
  author    = {Wang, Feifei and Tan, Zhentao and Wei, Tianyi
               and Wu, Yue and Huang, Qidong},
  title     = {{SimAC}: A Simple Anti-Customization Method for
               Protecting Face Privacy against Text-to-Image
               Synthesis of Diffusion Models},
  booktitle = {Proceedings of the IEEE/CVF Conference on
               Computer Vision and Pattern Recognition},
  pages     = {12047--12056},
  year      = {2024}
}

@inproceedings{yang2025antipure,
  author    = {Yang, Wenkui and Cao, Jie and Duan, Junxian and He, Ran},
  title     = {Towards Robust Defense against Customization via
               Protective Perturbation Resistant to Diffusion-based
               Purification},
  booktitle = {Proceedings of the IEEE/CVF International Conference
               on Computer Vision},
  pages     = {19290--19300},
  year      = {2025}
}

@inproceedings{hertz2023prompt,
  author    = {Hertz, Amir and Mokady, Ron and Tenenbaum, Jay
               and Aberman, Kfir and Pritch, Yael and Cohen-Or, Daniel},
  title     = {{Prompt-to-Prompt} Image Editing with Cross-Attention Control},
  booktitle = {International Conference on Learning Representations},
  year      = {2023},
  url       = {https://openreview.net/forum?id=_CDixzkzeyb}
}

@inproceedings{tang2023daam,
  author    = {Tang, Raphael and Liu, Linqing and Pandey, Akshat
               and Jiang, Zhiying and Yang, Gefei and Kumar, Karun
               and Stenetorp, Pontus and Lin, Jimmy and Ture, Ferhan},
  title     = {What the {DAAM}: Interpreting Stable Diffusion
               Using Cross Attention},
  booktitle = {Proceedings of the 61st Annual Meeting of the
               Association for Computational Linguistics (Volume 1:
               Long Papers)},
  pages     = {5644--5659},
  year      = {2023},
  doi       = {10.18653/v1/2023.acl-long.310}
}

@article{wang2022guided,
  author        = {Wang, Jinyi and Lyu, Zhaoyang and Lin, Dahua
                   and Dai, Bo and Fu, Hongfei},
  title         = {Guided Diffusion Model for Adversarial Purification},
  journal       = {arXiv preprint arXiv:2205.14969},
  year          = {2022},
  eprint        = {2205.14969},
  archivePrefix = {arXiv},
  url           = {https://arxiv.org/abs/2205.14969}
}

@inproceedings{song2021denoising,
  author    = {Song, Jiaming and Meng, Chenlin and Ermon, Stefano},
  title     = {Denoising Diffusion Implicit Models},
  booktitle = {International Conference on Learning Representations},
  year      = {2021},
  url       = {https://openreview.net/forum?id=St1giarCHLP}
}

@article{zhang2023practical,
  author  = {Zhang, Kai and Li, Yawei and Liang, Jingyun and
             Cao, Jiezhang and Zhang, Yulun and Tang, Hao and
             Fan, Deng-Ping and Timofte, Radu and Van Gool, Luc},
  title   = {Practical Blind Image Denoising via {Swin-Conv-UNet}
             and Data Synthesis},
  journal = {Machine Intelligence Research},
  volume  = {20},
  number  = {6},
  pages   = {822--836},
  year    = {2023},
  doi     = {10.1007/s11633-023-1466-0}
}

@inproceedings{yoon2021adversarial,
  title     = {Adversarial Purification with Score-based Generative Models},
  author    = {Yoon, Jongmin and Hwang, Sung Ju and Lee, Juho},
  booktitle = {Proceedings of the 38th International Conference on Machine Learning},
  series    = {Proceedings of Machine Learning Research},
  volume    = {139},
  pages     = {12062--12072},
  publisher = {PMLR},
  year      = {2021},
  url       = {https://proceedings.mlr.press/v139/yoon21a.html}
}

@inproceedings{cao2024impress,
  title     = {{IMPRESS}: Evaluating the Resilience of Imperceptible Perturbations Against Unauthorized Data Usage in Diffusion-Based Generative {AI}},
  author    = {Cao, Bochuan and Li, Changjiang and Wang, Ting and Jia, Jinyuan and Li, Bo and Chen, Jinghui},
  booktitle = {Advances in Neural Information Processing Systems},
  volume    = {36},
  year      = {2023},
  url       = {https://proceedings.neurips.cc/paper_files/paper/2023/hash/222dda29587fbc2979ca99fd5ed00735-Abstract-Conference.html}
}

@inproceedings{shan2023glaze,
  title     = {Glaze: Protecting Artists from Style Mimicry by {Text-to-Image} Models},
  author    = {Shan, Shawn and Cryan, Jenna and Wenger, Emily and Zheng, Haitao and Hanocka, Rana and Zhao, Ben Y.},
  booktitle = {32nd USENIX Security Symposium (USENIX Security 23)},
  pages     = {2187--2204},
  publisher = {USENIX Association},
  year      = {2023},
  url       = {https://www.usenix.org/conference/usenixsecurity23/presentation/shan}
}

@inproceedings{liang2023adversarial,
  title     = {Adversarial Example Does Good: Preventing Painting Imitation from Diffusion Models via Adversarial Examples},
  author    = {Liang, Chumeng and Wu, Xiaoyu and Hua, Yang and Zhang, Jiaru and Xue, Yiming and Song, Tao and Xue, Zhengui and Ma, Ruhui and Guan, Haibing},
  booktitle = {Proceedings of the 40th International Conference on Machine Learning},
  series    = {Proceedings of Machine Learning Research},
  volume    = {202},
  pages     = {20763--20786},
  publisher = {PMLR},
  year      = {2023},
  url       = {https://proceedings.mlr.press/v202/liang23g.html}
}

@article{liang2023mist,
  title   = {Mist: Towards Improved Adversarial Examples for Diffusion Models},
  author  = {Liang, Chumeng and Wu, Xiaoyu},
  journal = {arXiv preprint arXiv:2305.12683},
  year    = {2023},
  url     = {https://arxiv.org/abs/2305.12683}
}

@inproceedings{ho2020denoising,
  author    = {Ho, Jonathan and Jain, Ajay and Abbeel, Pieter},
  title     = {Denoising Diffusion Probabilistic Models},
  booktitle = {Advances in Neural Information Processing Systems},
  volume    = {33},
  pages     = {6840--6851},
  year      = {2020},
  publisher = {Curran Associates, Inc.}
}

@inproceedings{MSGM,
  author = {Jiang, Wan and Wang, He and Zhang, Xin and Guo, Dan and Fan, Zhaoxin and Diao, Yunfeng and Hong, Richang},
  title = {Moderating the Generalization of Score-based Generative Model},
  booktitle = {Proceedings of the IEEE/CVF International Conference on Computer Vision},
  pages = {360--369},
  year = {2025}
}

@inproceedings{Jiang2023Unlearnable,
  author    = {Jiang, Wan and Diao, Yunfeng and Wang, He and Sun, Jianxin and Wang, Meng and Hong, Richang},
  title     = {Unlearnable Examples Give a False Sense of Security: Piercing through Unexploitable Data with Learnable Examples},
  booktitle = {Proceedings of the 31st ACM International Conference on Multimedia},
  pages     = {8910--8921},
  year      = {2023},
  doi       = {10.1145/3581783.3611833}
}

@inproceedings{zhu2025gapdiff,
  author    = {Haotian Zhu and Shuchao Pang and Zhigang Lu and
               Yongbin Zhou and Minhui Xue},
  title     = {{GAP-Diff}: Protecting {JPEG}-Compressed Images
               from Diffusion-based Facial Customization},
  booktitle = {Network and Distributed System Security Symposium (NDSS)},
  year      = {2025},
  publisher = {Internet Society},
  doi       = {10.14722/ndss.2025.242088},
  url       = {https://doi.org/10.14722/ndss.2025.242088}
}

@inproceedings{liu2024understandingattention,
  author    = {Liu, Bingyan and Wang, Chengyu and Cao, Tingfeng and Jia, Kui and Huang, Jun},
  title     = {Towards Understanding Cross and Self-Attention in {Stable Diffusion} for Text-Guided Image Editing},
  booktitle = {Proceedings of the IEEE/CVF Conference on Computer Vision and Pattern Recognition},
  pages     = {7817--7826},
  year      = {2024},
  url       = {https://openaccess.thecvf.com/content/CVPR2024/html/Liu_Towards_Understanding_Cross_and_Self-Attention_in_Stable_Diffusion_for_Text-Guided_CVPR_2024_paper.html}
}

@inproceedings{li2024pid,
  author    = {Li, Ang and Mo, Yichuan and Li, Mingjie and Wang, Yisen},
  title     = {{PID}: Prompt-Independent Data Protection Against Latent Diffusion Models},
  booktitle = {Proceedings of the 41st International Conference on Machine Learning},
  series    = {Proceedings of Machine Learning Research},
  volume    = {235},
  pages     = {28421--28447},
  year      = {2024},
  url       = {https://proceedings.mlr.press/v235/li24ay.html}
}

@article{wang2004image,
  author  = {Wang, Zhou and Bovik, Alan C. and Sheikh, Hamid R. and Simoncelli, Eero P.},
  title   = {Image Quality Assessment: From Error Visibility to Structural Similarity},
  journal = {IEEE Transactions on Image Processing},
  volume  = {13},
  number  = {4},
  pages   = {600--612},
  year    = {2004},
  doi     = {10.1109/TIP.2003.819861}
}
}

\clearpage
\appendix
\twocolumn[\centering\Large\bfseries Supplementary Material\par\vspace{1em}]
\setcounter{table}{0}
\renewcommand{\thetable}{S\arabic{table}}
\providecommand{\theHtable}{}
\renewcommand{\theHtable}{supp.\arabic{table}}
\setcounter{figure}{0}
\renewcommand{\thefigure}{S\arabic{figure}}
\providecommand{\theHfigure}{}
\renewcommand{\theHfigure}{supp.\arabic{figure}}
\setcounter{equation}{0}
\renewcommand{\theequation}{S\arabic{equation}}
\providecommand{\theHequation}{}
\renewcommand{\theHequation}{supp.\arabic{equation}}
\setcounter{algorithm}{0}
\renewcommand{\thealgorithm}{S\arabic{algorithm}}
\providecommand{\theHalgorithm}{}
\renewcommand{\theHalgorithm}{supp.\arabic{algorithm}}

\section{Implementation Details}
\label{sec:supp_implementation}

Following the main setup (frozen SD v1.5 at $512\times512$ resolution, $R=13$ rounds of $S=20$ DDIM updates, $\lambda_{\mathrm{attn}}=0.075$, and $\lambda_{\mathrm{rec}}=0.35$), each round forward-noises the latent with a noising strength of $0.15$. We use two separate text conditions during purification: $c_{\mathrm{attn}}$ (``a photo of sks person'') for person-token attention measurement and attention guidance (AG), and $c_{\mathrm{den}}$ (``a clean high-quality portrait photo, natural details, no artifacts'') for DDIM noise prediction. Algorithm~\ref{alg:supp_iapure} summarizes the full purification pipeline, including the execution order of AG, reconstruction anchoring (RA), and post-purification refinement.
\begin{algorithm}[H]
    \caption{IAPure purification}
    \label{alg:supp_iapure}
    \small
    \begin{algorithmic}[1]
        \Require Protected image $x^p$, prompts $c_{\mathrm{attn}}$ and $c_{\mathrm{den}}$
        \State $z\gets\mathcal{E}(x^p)$
        \For{$k=1,\ldots,13$}
            \State $z_{t_{20}}\gets\sqrt{\bar\alpha_{t_{20}}}z+
                \sqrt{1-\bar\alpha_{t_{20}}}\epsilon$,
                $\epsilon\sim\mathcal{N}(0,\mathbf{I})$
            \For{$j=20,19,\ldots,1$}
                \State $t\gets t_j$, $t^-\gets t_{j-1}$, $\widetilde z_t\gets z_t$
                \If{$k\leq10$ and $j\in\{19,17,15,13\}$}
                    \State Measure $m_t(z_t)$ at Down~1.0 using $c_{\mathrm{attn}}$
                    \If{$m_t(z_t)<r_t$}
                        \State Apply AG with $c_{\mathrm{attn}}$ to obtain $\widetilde z_t$
                    \EndIf
                \EndIf
                \State Predict $\epsilon_\theta(\widetilde z_t,t,c_{\mathrm{den}})$
                \State Obtain $\overline z_{t^-}$ and $\widehat z_{0,t}$ by DDIM
                \State $z_{t^-}\gets\overline z_{t^-}$
                \If{$j\in\{19,17,15,13,11,9,7,5,3\}$}
                    \State Apply RA to $z_{t^-}$ using $\widehat z_{0,t}$ and $x^p$
                \EndIf
            \EndFor
            \State $z\gets z_{t_0}$
        \EndFor
        \State \Return $\mathrm{SCUNet}(\mathcal{D}(z))$
    \end{algorithmic}
\end{algorithm}

\paragraph{Guidance Schedule.}
We index the 20 DDIM updates by $j=20,19,\ldots,1$ from higher to lower noise, with $t_j$ denoting the corresponding diffusion timestep. AG checks the person-token response at $j\in\{19,17,15,13\}$ in the first 10 rounds and updates the latent only when $m_t(z_t)<r_t$, where $r_t=1.5\mu_t$ is the activation threshold in Table~\ref{tab:supp_attention_targets}. RA is applied at $j\in\{19,17,15,13,11,9,7,5,3\}$ in all 13 rounds. This schedule restricts semantic rectification to higher-noise steps and early rounds, when the visual content is still coarse, while reserving lower-noise steps and the final three rounds exclusively for RA to faithfully restore fine facial details. When both operations are active at the same step, AG first rectifies the noisy latent, DDIM then predicts the clean latent and next state, and RA anchors the latter using that clean prediction (Eqs.~(7)--(10) of the main paper).

\begin{table}[!htbp]
    \centering
    \caption{Person-token attention activation thresholds $r_t=1.5\mu_t$ at the four AG steps, shared across protection conditions and datasets.}
    \label{tab:supp_attention_targets}
    \footnotesize
    \setlength{\tabcolsep}{0pt}
    \begin{tabular*}{\columnwidth}{@{\extracolsep{\fill}}lrrrr@{}}
        \toprule
        $j$ & 19 & 17 & 15 & 13 \\
        \midrule
        $r_t$ & 0.0101634334 & 0.0099760420 & 0.0097377074 & 0.0094401289 \\
        \bottomrule
    \end{tabular*}
    \vspace{-5pt}
\end{table}

\paragraph{Attention Reference Thresholds.}
Following Eq.~(5) of the main paper, we first compute the clean mean response $\mu_t$ over an offline set $\mathcal{X}_{\mathrm{clean}}$ of 1,164 clean face images sampled from CelebA-HQ and VGGFace2. In Eq.~(6) of the main paper, we set $\tau=-0.5$, yielding the effective activation threshold $r_t=(1-\tau)\mu_t=1.5\mu_t$ listed in Table~\ref{tab:supp_attention_targets}. Setting $r_t$ above $\mu_t$ provides moderate headroom to counteract residual perturbation suppression repeatedly reintroduced by RA. Compressing the statistics of such a large set of faces into a single scalar per timestep removes identity-specific information, yielding a generic person-level reference that generalizes to unseen identities. These thresholds remain fixed during purification and are shared across all datasets and protection methods.

\paragraph{Gradient Normalization and Timestep Scaling.}
For both AG and RA, we normalize each image's guidance gradient by its mean absolute value across the latent dimensions:
\begin{equation}
    \mathcal{N}(g)
    =\frac{g}{\max\!\left(\operatorname{mean}|g|,10^{-8}\right)}.
    \label{eq:supp_gradient_normalization}
\end{equation}
Specifically, the gradients in Eqs.~(7) and~(10) of the main paper are replaced by $\mathcal{N}(g)$, where AG differentiates with respect to $z_t$, and RA differentiates with respect to $\widehat z_{0,t}$ to update $\overline z_{t^-}$. Both AG and RA share the timestep-dependent scaling factor
\begin{equation}
    \eta_t=0.7\sqrt{1-\bar\alpha_t+10^{-8}},
    \label{eq:supp_step_scale}
\end{equation}
which applies stronger guidance at higher noise levels when the latent structure is still coarse, and progressively attenuates the update magnitude as the noise level decreases so that late-stage updates do not disrupt fine image details or introduce visual artifacts.

\paragraph{Adaptation of the Image Refiner.}
The pretrained SCUNet is trained for blind denoising of conventional corruptions such as sensor noise, resizing, and JPEG artifacts, whereas the decoded outputs of IAPure's diffusion stage mainly exhibit iterative diffusion blurring, fine-detail loss, and residual artifacts. This degradation domain gap makes off-the-shelf denoising prone to over-smoothing, as shown in Table~\ref{tab:supp_refiner_eval}: compared with \textit{w/o SCUNet}, directly applying \textit{Official SCUNet} noticeably degrades visual quality on VGGFace2, raising BRISQUE from $35.47$/$33.21$ to $48.59$/$50.07$ and PIQE from $39.01$/$42.23$ to $69.55$/$71.39$ under Anti-DreamBooth and BlurGuard+Anti-DreamBooth, respectively.

\begin{table}[H]
    \centering
    \caption{Comparison of post-purification refinement variants on VGGFace2 under SD v1.5 DreamBooth across 25 identities with 80 generations each, evaluated on identities disjoint from the adaptation set. Best results per setting are in \textbf{bold}.}
    \label{tab:supp_refiner_eval}
    \footnotesize
    \setlength{\tabcolsep}{0pt}
    \begin{tabular*}{\columnwidth}{@{\extracolsep{\fill}}lrrr@{}}
        \toprule
        Refiner & {\scriptsize BRISQUE$\downarrow$} & {\scriptsize PIQE$\downarrow$} & {\scriptsize ISM$\uparrow$} \\
        \midrule
        \multicolumn{4}{@{}l}{\textit{Anti-DreamBooth ($6.375/255$)}} \\
        \addlinespace[2pt]
        w/o SCUNet & 35.47 & \textbf{39.01} & 0.635 \\
        Official SCUNet & 48.59 & 69.55 & \textbf{0.650} \\
        Adapted SCUNet & \textbf{32.48} & 46.42 & 0.641 \\
        \midrule
        \multicolumn{4}{@{}l}{\textit{BlurGuard+Anti-DreamBooth}} \\
        \addlinespace[2pt]
        w/o SCUNet & 33.21 & \textbf{42.23} & 0.637 \\
        Official SCUNet & 50.07 & 71.39 & 0.638 \\
        Adapted SCUNet & \textbf{30.89} & 45.78 & \textbf{0.643} \\
        \bottomrule
    \end{tabular*}
    \vspace{-5pt}
\end{table}

To bridge this gap, we fine-tune SCUNet from its official pretrained checkpoint on a small adaptation set of 160 protected and 80 clean images, strictly excluding all identities evaluated in this paper. 
To span degradations across perturbation strengths, the protected subset contains 40 samples each from Anti-DreamBooth at $6.375/255$, PID~\citep{li2024pid} at $12.75/255$, and two defenses outside the main evaluation: DisDiff~\citep{liu2024disdiff} at $12.75/255$, and ACE~\citep{zheng2025targeted} at $4/255$. 
Passing all 240 images through the frozen IAPure diffusion stage and collecting the initial input plus all 13 round states yields 3,360 VAE-decoded states paired with their clean targets. Each training batch mixes trajectory pairs from protected/clean inputs with direct clean-to-clean pairs to prevent over-editing sharp images. Updating only SCUNet for 2,500 AdamW steps with Charbonnier and VGG-LPIPS~\citep{zhang2018unreasonable} losses, we keep the resulting checkpoint fixed across all evaluations and will release it publicly.

As shown in Table~\ref{tab:supp_refiner_eval}, \textit{Adapted SCUNet} mitigates the over-smoothing of \textit{Official SCUNet}, lowering BRISQUE to $32.48$/$30.89$ and PIQE to $46.42$/$45.78$ while maintaining comparable ISM. Compared with \textit{w/o SCUNet}, it further improves BRISQUE alongside small ISM gains; although refinement may mildly smooth some fine textures and slightly raise PIQE, PIQE still stays well below both \textit{Official SCUNet} and competing diffusion purifiers. Notably, even \textit{w/o SCUNet} already reaches an ISM of $0.635$ and $0.637$, surpassing all competing diffusion purifiers in Table~1 of the main paper, whereas retaining the same adapted SCUNet without RA and AG in Table~6 yields low ISM of $0.303$ and $0.124$. This contrast suggests that the diffusion-stage guidance accounts for most of the identity recovery, while the adapted refiner primarily contributes to visual quality restoration. 
Moreover, this fixed refiner achieves comparable quality gains on unseen BlurGuard+Anti-DreamBooth as on Anti-DreamBooth, and generalizes across all remaining unseen defenses, larger budgets, LoRA, and SD v2.1 transfer (Tables~1 and~3--5 of the main paper), indicating that it adapts to the degradations induced by IAPure's diffusion stage.

\section{Attention Analysis and Layer Selection}
\label{sec:supp_layer_selection}

Following the diagnostic setup in Sec.~3.2 of the main paper (frozen SD v1.5 at $t=25$), we analyze cross-attention responses across U-Net layers to justify selecting Down~1.0 (\path{down_blocks.1.attentions.0.transformer_blocks.0.attn2}, $32\times32$) for AG.

\begin{figure}[!htbp]
    \centering
    \includegraphics[width=0.85\columnwidth]{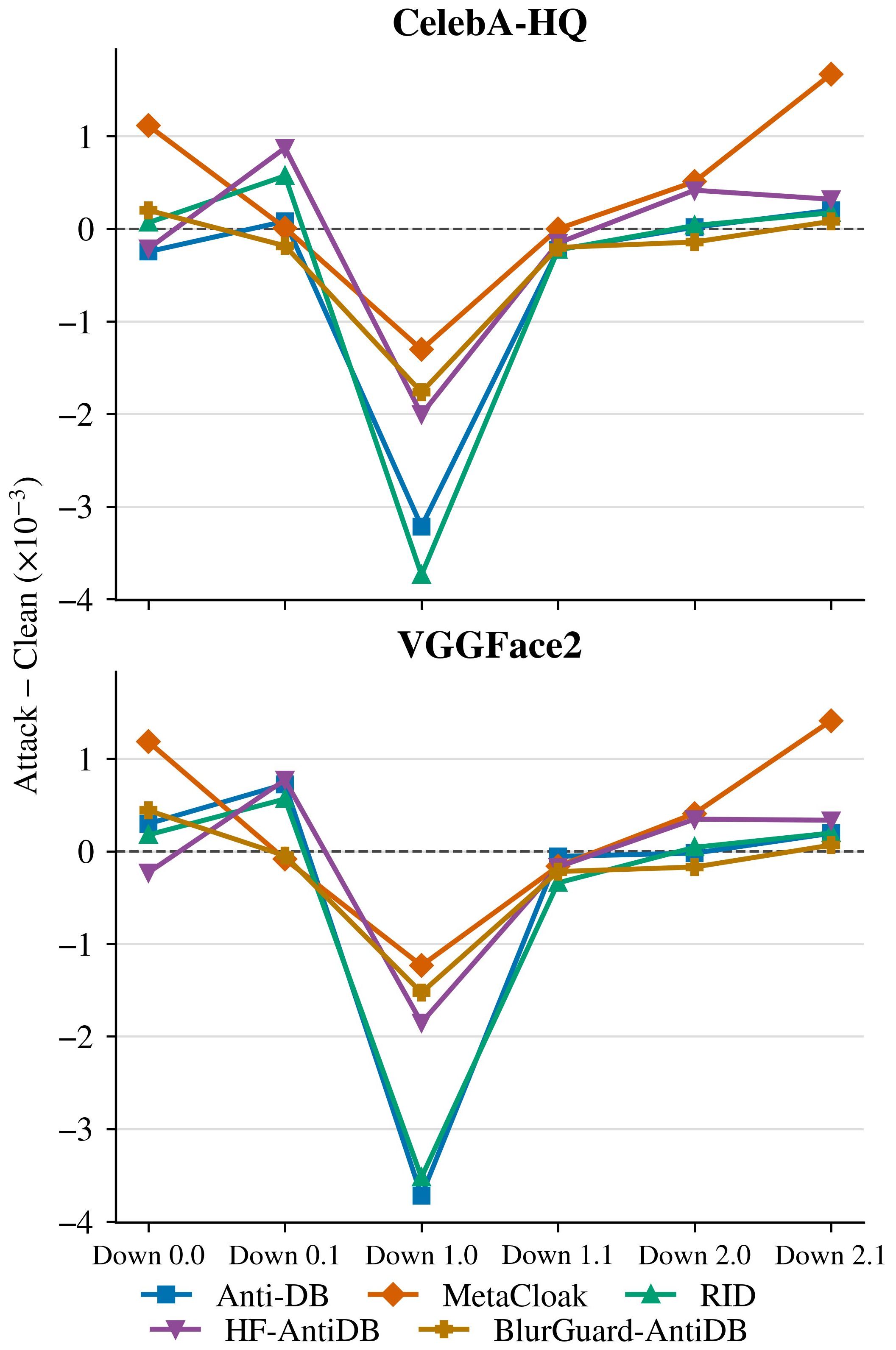}
    \caption{Layer-wise person-token response changes at $t=25$.
    Values denote mean paired differences over 25 identities with 4 matched image pairs per identity per defense on each dataset.}
    \label{fig:supp_layer_change}
    \vspace{-5pt}
\end{figure}

\paragraph{Quantitative and Qualitative Layer Comparison.}
Figure~\ref{fig:supp_layer_change} compares the mean paired response change from clean to protected images across all six encoder cross-attention layers over 25 identities, with 4 matched image pairs per identity per defense. On both CelebA-HQ and VGGFace2, the earlier \mbox{Down~0.0/0.1} and deeper \mbox{Down~1.1--2.1} encoder layers exhibit small or inconsistent fluctuations around zero across defenses, whereas Down~1.0 shows a pronounced, consistent drop under every evaluated defense.

\begin{figure*}[p]
    \centering
    \includegraphics[
        width=0.98\textwidth,
        height=0.43\textheight,
        keepaspectratio
    ]{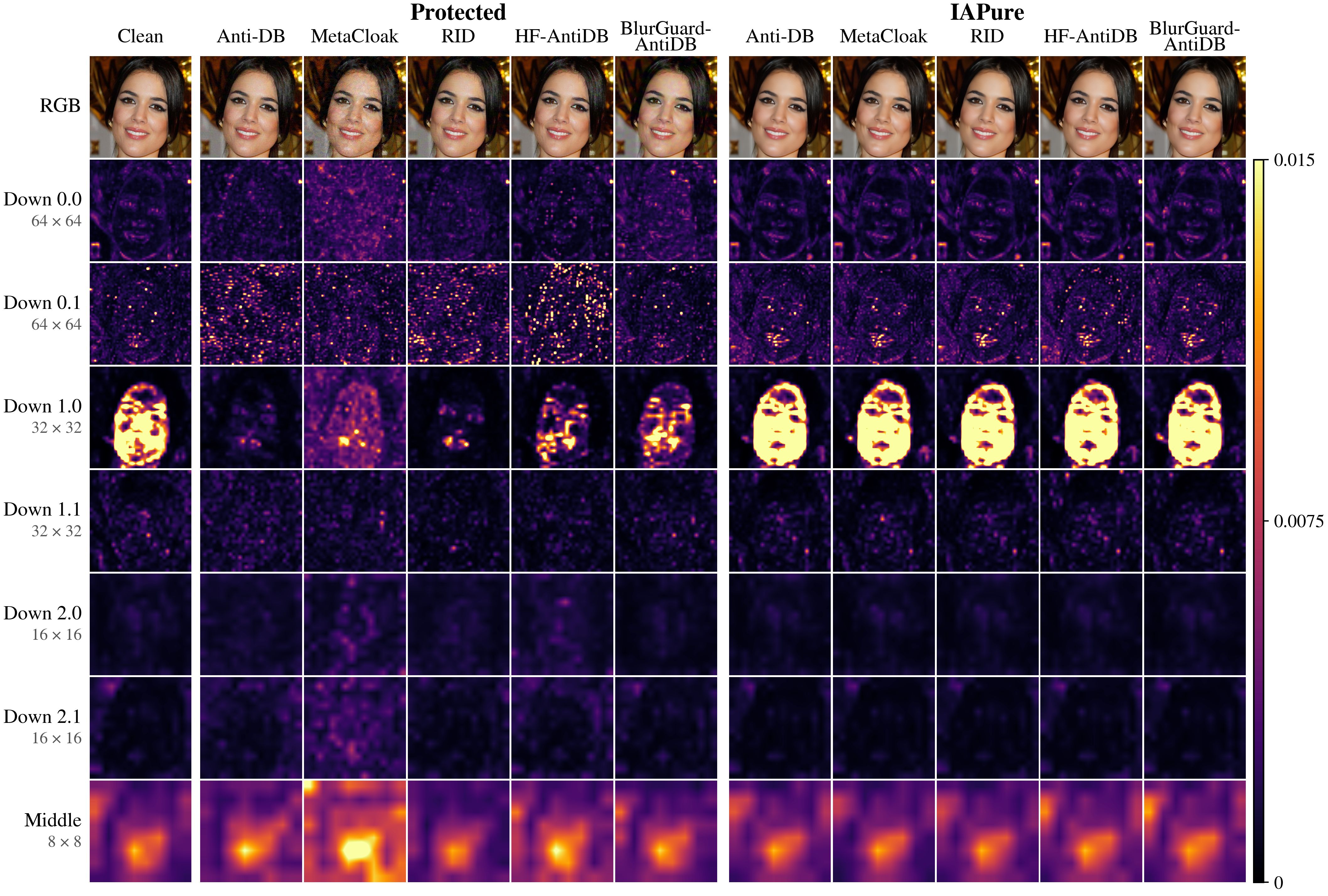}
    \vspace{-2pt}
    \caption{Layer-wise person-token attention maps on VGGFace2
    at $t=25$ (Example~1, shared scale $[0,0.015]$).}
    \label{fig:supp_attention_1}
\end{figure*}

\begin{figure*}[p]
    \centering
    \includegraphics[
        width=0.98\textwidth,
        height=0.43\textheight,
        keepaspectratio
    ]{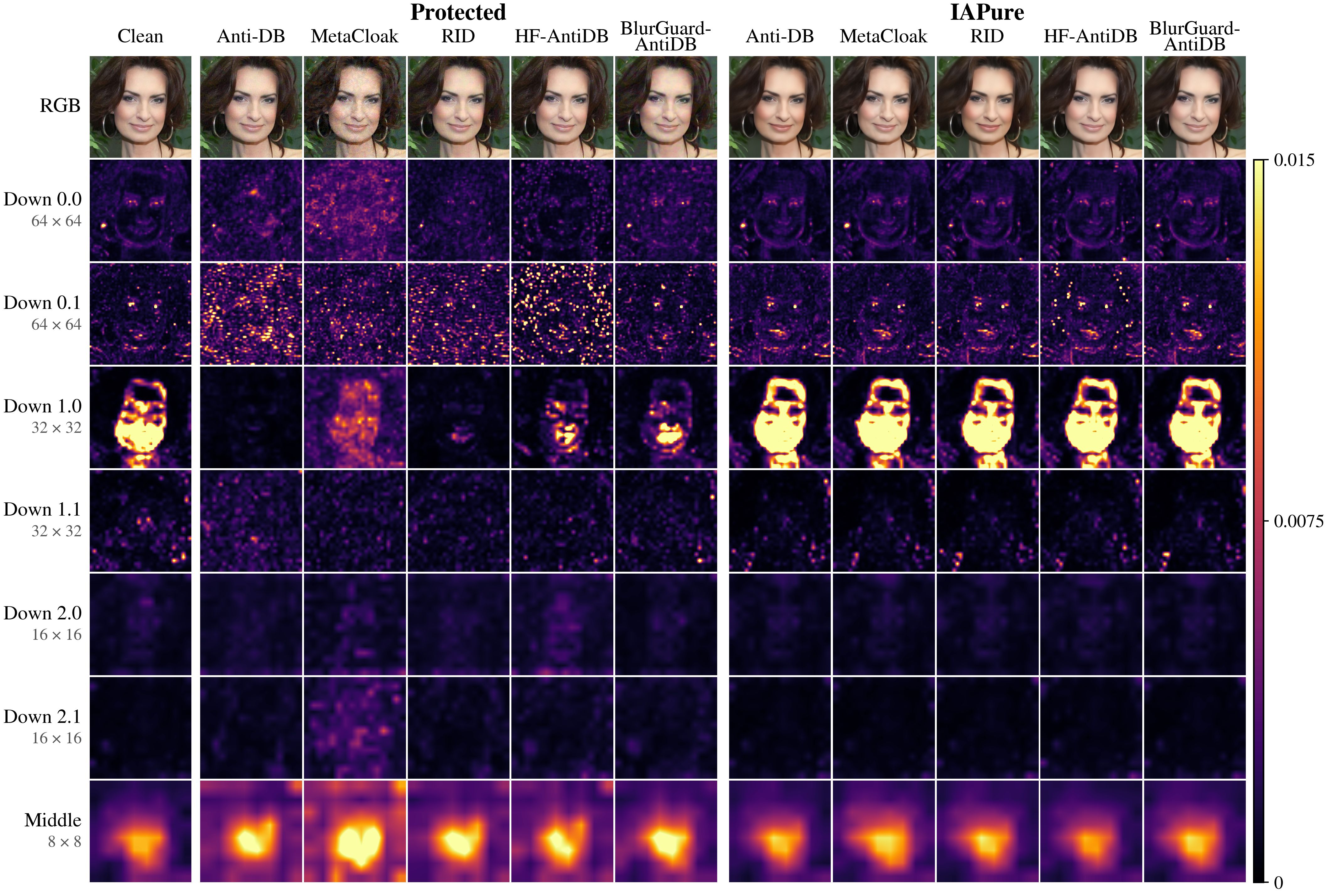}
    \vspace{-2pt}
    \caption{Layer-wise person-token attention maps on VGGFace2
    at $t=25$ (Example~2, shared scale $[0,0.015]$).}
    \label{fig:supp_attention_2}
\end{figure*}

\begin{figure*}[p]
    \centering
    \includegraphics[
        width=0.98\textwidth,
        height=0.43\textheight,
        keepaspectratio
    ]{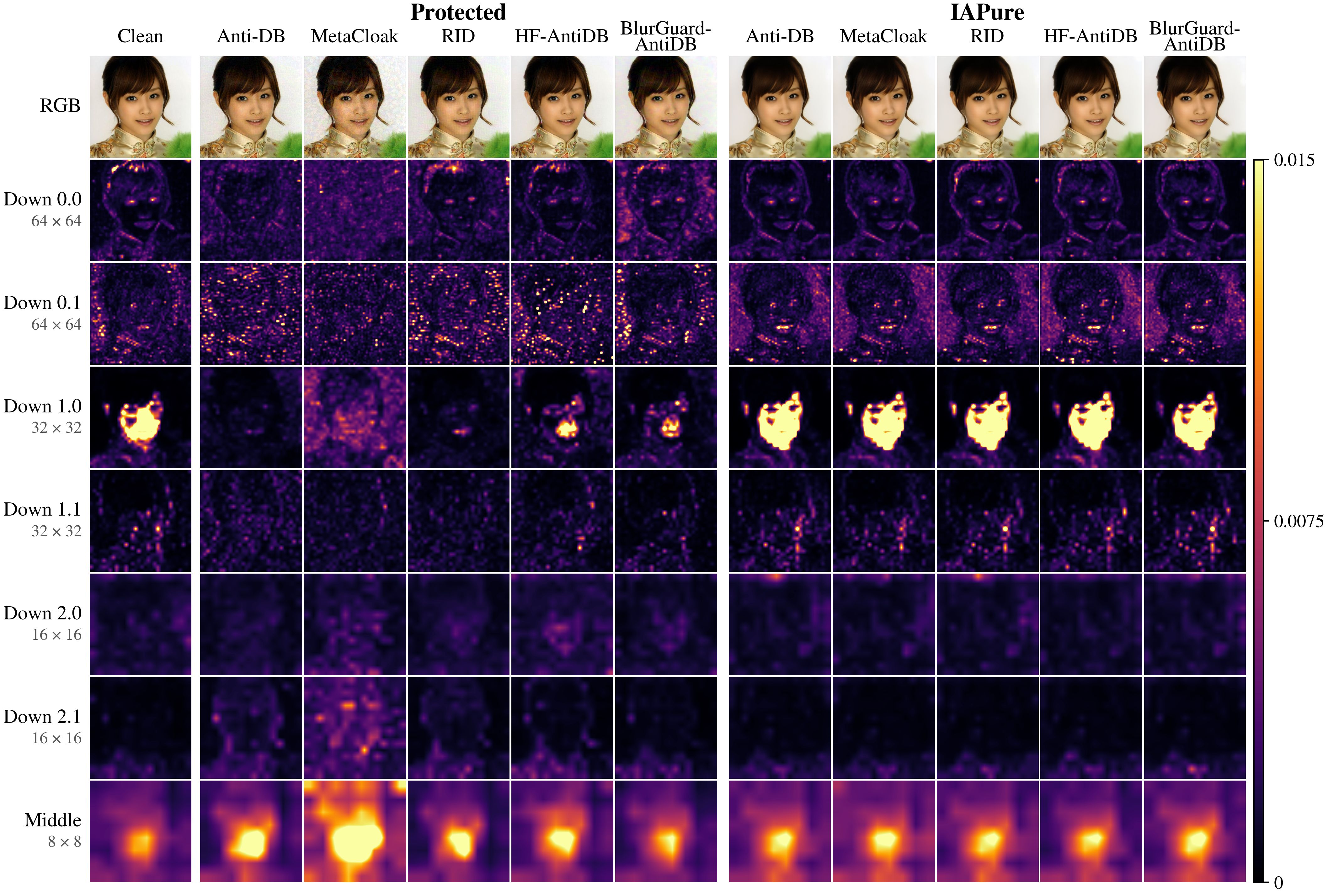}
    \vspace{-2pt}
    \caption{Layer-wise person-token attention maps on VGGFace2
    at $t=25$ (Example~3, shared scale $[0,0.015]$).}
    \label{fig:supp_attention_3}
\end{figure*}

The layer-wise visualizations in Figs.~\ref{fig:supp_attention_1}--\ref{fig:supp_attention_3} further explain why other layers are unsuitable: \mbox{Down~0.0} and \mbox{Down~0.1} ($64\times64$) mainly capture fine textures and show scattered noise speckles under protection; \mbox{Down~1.1}, \mbox{Down~2.0}, and \mbox{Down~2.1} exhibit weak responses across all inputs; and the \mbox{Middle} layer ($8\times8$) is spatially too coarse and even intensifies under defenses such as MetaCloak. In contrast, Down~1.0 produces a sharp, face-centered response on clean images that collapses under all five defenses and is consistently restored by IAPure on the same display scale. Together, clear facial localization and consistent sensitivity to protective perturbations make Down~1.0 the most suitable layer for AG.

\begin{figure}[!htbp]
    \centering
    \includegraphics[width=\linewidth]{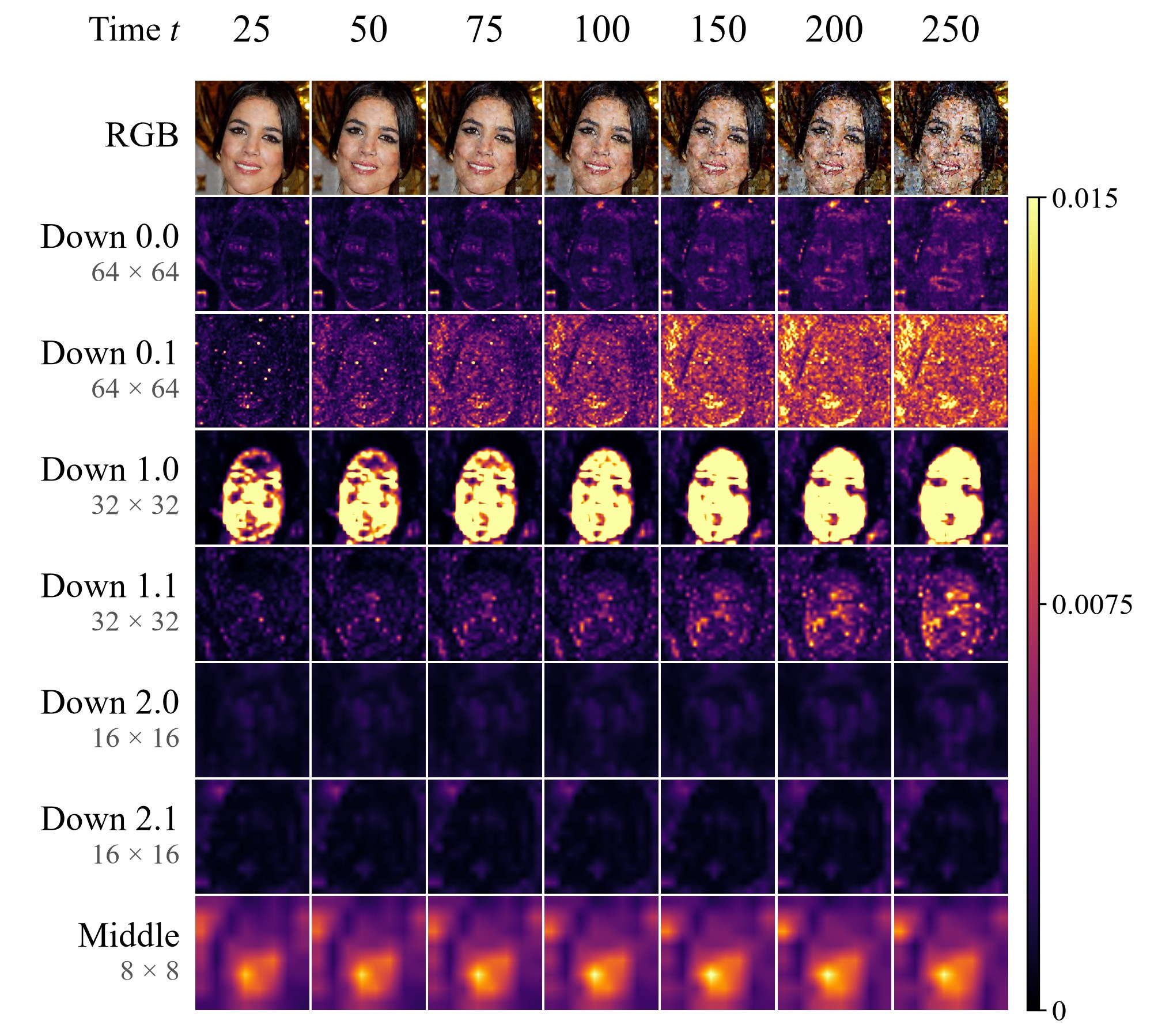}
    \caption{Layer-wise \textit{person}-token attention maps across diffusion timesteps.}
    \label{fig:supp_timestep_attention}
    \vspace{-10pt}
\end{figure}

\paragraph{Stability Across Diffusion Timesteps.}
To verify that the face-centered response of Down~1.0 is not specific to the diagnostic timestep ($t=25$) and remains reliable throughout the noisy denoising stages where AG operates, Fig.~\ref{fig:supp_timestep_attention} visualizes layer-wise \textit{person}-token attention maps for the prompt ``a photo of sks person'' from $t=25$ to $t=250$ on the shared scale $[0,0.015]$. Across the entire range, spanning both our diagnostic timestep and the active purification regime for $t\le150$ at noising strength $0.15$, Down~1.0 consistently maintains a strong, well-localized response aligned with the facial region, even as input noise visibly increases. In contrast, \mbox{Down~0.1} degrades into diffuse background-and-foreground noise as $t$ grows, \mbox{Down~0.0} and \mbox{Down~1.1--2.1} remain weak or scattered, and the \mbox{Middle} layer stays spatially too coarse. This cross-timestep stability confirms that Down~1.0 provides a reliable facial attention signal across the denoising trajectory used by IAPure.

\begin{figure}[!htbp]
    \centering
    \includegraphics[width=\linewidth]{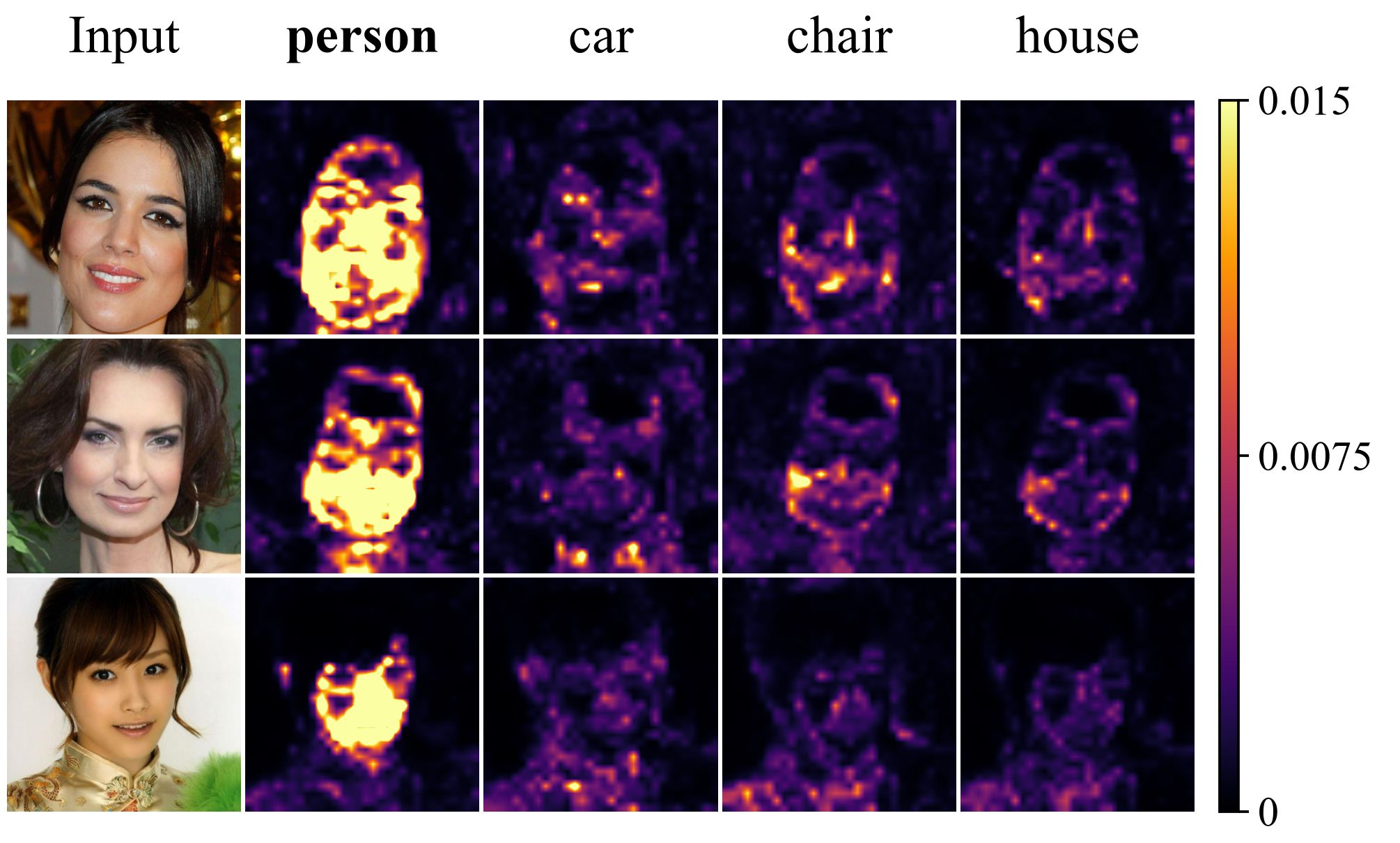}
    \caption{Down~1.0 attention maps at $t=25$ for token $*$ in ``a photo of sks $*$''.}
    \label{fig:supp_prompt_specificity}
\end{figure}

\paragraph{Semantic Specificity of the Person Token.}
To verify that the Down~1.0 response genuinely captures \textit{person}-level semantics rather than generic foreground saliency or a positional bias of the final noun token, we hold the prompt template ``a photo of sks $*$'', token position, input images, layer (Down~1.0), and display scale ($[0,0.015]$) fixed, and replace $*$ with three semantically unrelated object nouns (\textit{car}, \textit{chair}, and \textit{house}). As shown in Fig.~\ref{fig:supp_prompt_specificity}, across all three clean face examples, \textit{person} consistently elicits strong, concentrated activation over the facial region, whereas \textit{car}, \textit{chair}, and \textit{house} collapse to weak, sparse, and unfocused responses. This contrast confirms that Down~1.0 reflects genuine person-concept semantic grounding in the pretrained denoiser, directly supporting our use of \textit{person}-token attention as an identity-relevant guidance signal in Secs.~3.2--3.3 of the main paper.

\begin{figure}[!htbp]
    \centering
    \includegraphics[width=\linewidth]{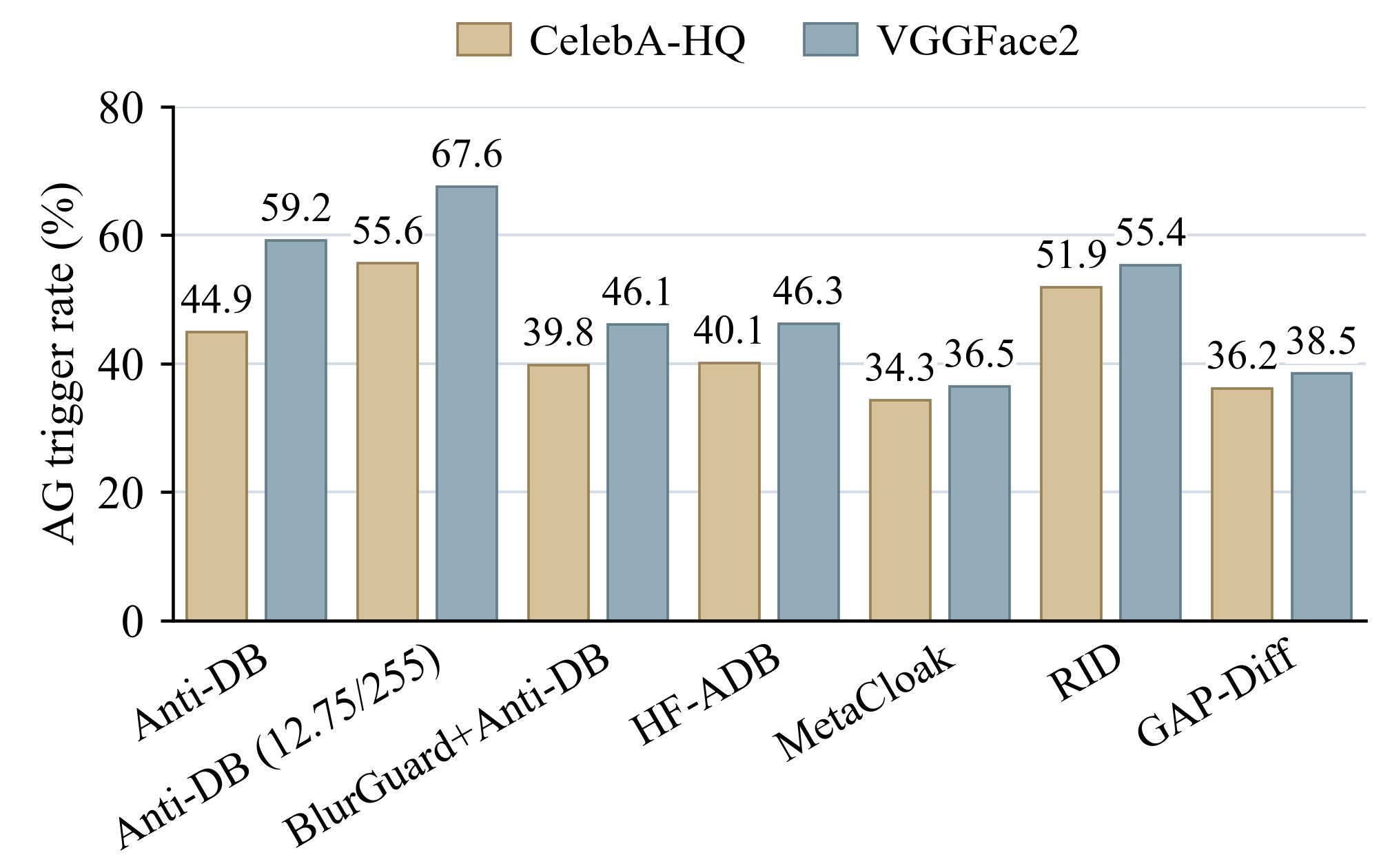}
    \caption{AG trigger rates over 40 candidate steps per image
    across 25 identities per dataset.}
    \label{fig:supp_trigger_rates}
\end{figure}

\paragraph{Frequency of Attention Updates.}
During the first 10 purification rounds, AG performs 4 checks per round, yielding 40 candidate steps per image and triggering an update whenever $m_t(z_t)<r_t$. Figure~\ref{fig:supp_trigger_rates} reports the trigger rates across all seven evaluated defense settings on CelebA-HQ and VGGFace2 over 25 identities each: six DreamBooth configurations with 4 images per identity and the LoRA-based GAP-Diff defense with 12 images per identity, totaling 900 images and 36,000 candidate steps per dataset.

Overall, AG fires at $41.69\%$ of candidate steps on CelebA-HQ (15,008) and $47.37\%$ on VGGFace2 (17,054), reflecting the interplay between RA and AG: as RA anchors denoising to $x^p$ for identity fidelity, it reintroduces residual perturbation cues that repeatedly trigger AG. The rate also scales with suppression severity---doubling the Anti-DreamBooth budget from $6.375/255$ to $12.75/255$ raises activation from $44.9\%$ to $55.6\%$ on CelebA-HQ and $59.2\%$ to $67.6\%$ on VGGFace2, and stronger suppressors in Fig.~\ref{fig:supp_layer_change} (Anti-DB, RID) trigger AG more often than milder ones (MetaCloak). Meanwhile, gating by $r_t$ skips over half of the candidate steps once attention recovers, avoiding unnecessary edits and identity drift.

\section{Limitations of No-Reference Quality Metrics}
\label{sec:supp_nriqa_limitations}

\begin{figure}[H]
    \centering
    \includegraphics[width=\linewidth]{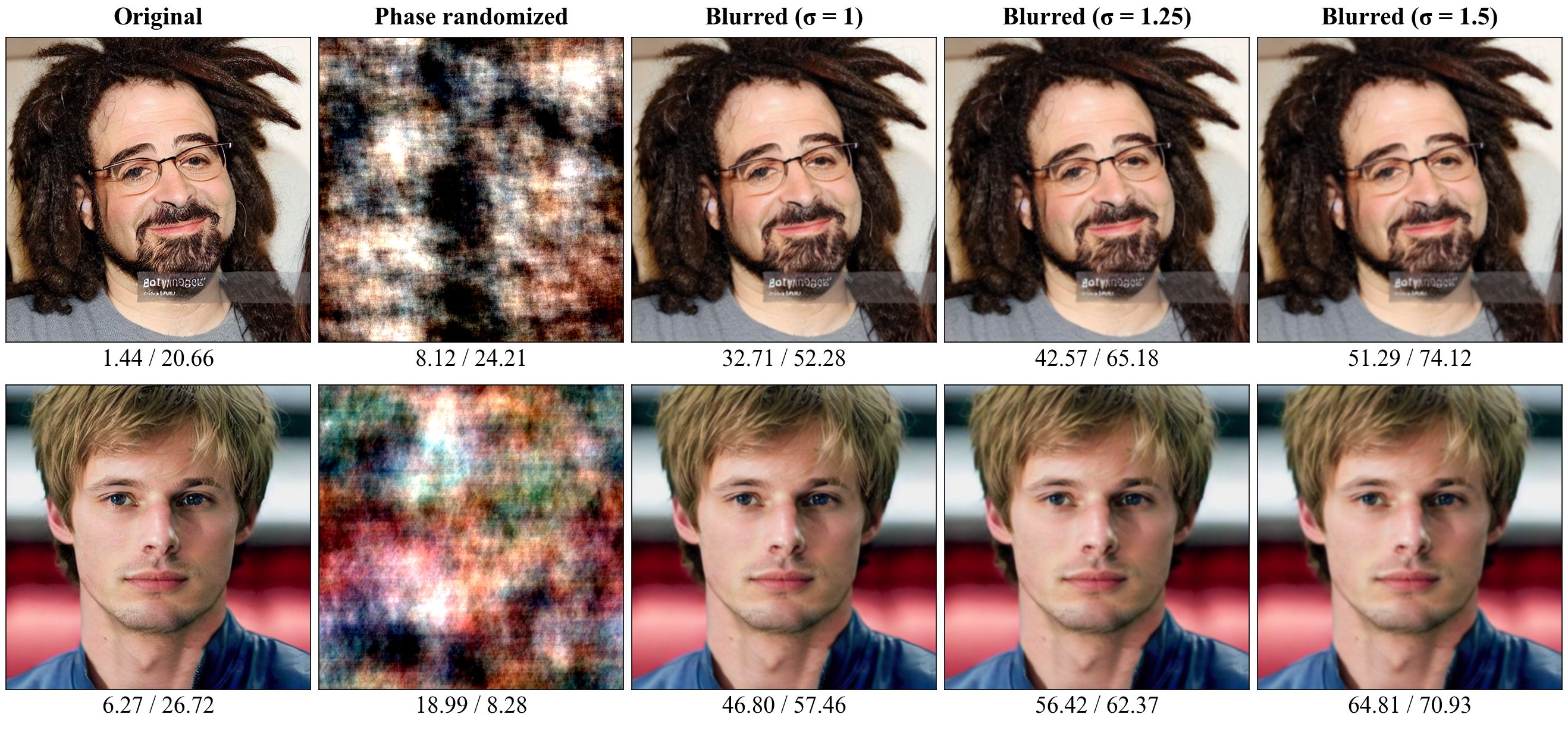}
    \caption{Diagnostic examples from VGGFace2 (top) and CelebA-HQ (bottom) under phase randomization and Gaussian blur, with BRISQUE$\downarrow$ / PIQE$\downarrow$ beneath each image.}
    \label{fig:supp_nriqa_failure}
\end{figure}

To illustrate why severely distorted generations such as \textit{None}$^\dagger$, \textit{JPEG}$^\dagger$, and \textit{Backbone}$^\dagger$ in the main paper can obtain lower BRISQUE and PIQE scores than diffusion purifiers despite low ISM, we evaluate 150 clean-trained SD v1.5 DreamBooth generations across 50 identities with 3 fixed samples each. We apply two controlled degradations: \emph{full phase randomization} using a shared random Fourier phase across RGB channels, and \emph{progressive Gaussian blur} with $\sigma=1, 2$ in Table~\ref{tab:supp_nriqa_diagnostic} and $\sigma=1, 1.25, 1.5$ in Fig.~\ref{fig:supp_nriqa_failure}. Although phase randomization completely erases facial structure, leaving $0/150$ RetinaFace~\citep{deng2020retinaface} detections and an SSIM~\citep{wang2004image} of $0.112$, it still yields far lower BRISQUE and PIQE scores than blurred faces, and even achieves a lower PIQE than the clean originals at $15.85$ vs.\ $30.52$.

This discrepancy occurs because BRISQUE and PIQE assess low-level local luminance and texture statistics without modeling global facial geometry: dense high-frequency noise or residual perturbation artifacts can score favorably, whereas mild smoothing is heavily penalized. Conversely, once recognizable facial structure is preserved, both metrics track visual degradation reliably, rising monotonically with blur severity in both Table~\ref{tab:supp_nriqa_diagnostic} and Fig.~\ref{fig:supp_nriqa_failure}. Therefore, BRISQUE and PIQE are meaningful indicators of sharpness and local fidelity only after facial identity and structure are verified by ISM and visual inspection, which motivates excluding structurally distorted entries ($^\dagger$) from BRISQUE/PIQE rankings in Tables~1 and~3--6 of the main paper.

\begin{table}[H]
    \centering
    \caption{Controlled diagnostic over 150 clean-trained DreamBooth generations (50 identities, 3 fixed samples each).}
    \label{tab:supp_nriqa_diagnostic}
    \footnotesize
    \setlength{\tabcolsep}{3.5pt}
    \begin{tabular}{@{}lrrrr@{}}
        \toprule
        Condition & BRISQUE$\downarrow$ & PIQE$\downarrow$ & SSIM$\uparrow$ & Face Det.$\uparrow$ \\
        \midrule
        Original & 15.23 & 30.52 & 1.000 & 149/150 \\
        Phase randomized & 26.90 & 15.85 & 0.112 & 0/150 \\
        Gaussian blur ($\sigma=1$) & 42.93 & 64.80 & 0.948 & 149/150 \\
        Gaussian blur ($\sigma=2$) & 68.35 & 85.90 & 0.840 & 149/150 \\
        \bottomrule
    \end{tabular}
    \vspace{-5pt}
\end{table}

\clearpage

\end{document}